\pdfoutput=1

\newcommand{\ifarxiv}[2]{#1}
\documentclass[letterpaper, 10pt, conference]{IEEEtran}
\IEEEoverridecommandlockouts
\usepackage{cite}
\usepackage{amsmath,amssymb,amsfonts,bm}
\usepackage{booktabs}
\usepackage{multirow}
\usepackage{array}
\usepackage{enumitem}
\usepackage{graphicx}
\usepackage{xcolor}
\usepackage{microtype}
\ifarxiv{\usepackage[hidelinks,hypertexnames=false]{hyperref}}{}

\providecommand{\url}[1]{\texttt{#1}}
\makeatletter
\providecommand{\bstctlcite}[1]{\@bsphack\@for\@citeb:=#1\do{\edef\@citeb{\expandafter\@firstofone\@citeb}\if@filesw\immediate\write\@auxout{\string\citation{\@citeb}}\fi}\@esphack}
\makeatother

\newcommand{\ecchunk}{\textsc{EC-Chunk}}
\newcommand{\ecscac}{\textsc{EC-SCAC}}
\newcommand{\mpcmr}{\texttt{MPC-MR}}
\newcommand{\npjr}{\texttt{NP-JR}}
\newcommand{\pislew}{\Pi_{\mathrm{Slew}}}
\newcommand{\R}{\mathbb{R}}

\title{\LARGE \bf
Execution-Constrained Action-Chunk Learning\\
for Few-Episode Quadruped Locomotion Adaptation
}

\author{%
\IEEEauthorblockN{Yumu Wang}%
\IEEEauthorblockA{College of Electronics and Information Engineering, Shenzhen University, Shenzhen, China\\
\texttt{caymanwang65@gmail.com}\\[-1.4em]}%
}

\begin{document}

\maketitle
\bstctlcite{IEEEexample:BSTcontrol}
\thispagestyle{empty}
\pagestyle{empty}
\setlength{\abovedisplayskip}{3.5pt plus 1pt minus 1pt}
\setlength{\belowdisplayskip}{3.5pt plus 1pt minus 1pt}

\begin{abstract}
Frozen quadruped controllers degrade at localized contacts under unperceived stair offsets or unmodeled payloads. We present \textbf{\ecchunk{}}, an execution-constrained semi-Markov interface aligning action chunks to controller clocks, discounting elapsed time, enforcing Generation-0 equivalence under causal slew and Simplex filters, and auditing consumed commands ($u_{\text{raw}}\to\dots\to a_{\text{cons}}$). Atop \ecchunk{}, we compare our structured off-policy learner \textbf{\ecscac{}} with flat TD3 and \texttt{Online-Chunk-PPO} as complete packages in GPU PhysX. On a cross-solver neural policy at $5.5\,\mathrm{kg}$, \ecscac{} gains $+120.58$ return and recovers $+23.13$ from scratch in two generations after reversal. Across $2{,}461$ new NMPC/WBC stair episodes ($12$ training episodes per seed; $0.85\text{--}3.71\,\mathrm{min}$ scored walking), \ecscac{} and \texttt{PPO} keep $0.0\%$ blind and compound holdout trunk clipping versus $32.2\%\text{--}42.0\%$ for TD3. \texttt{PPO} leads \texttt{Rev} ($7.00$ vs.\ $4.30$ steps), whereas \ecscac{}\texttt{-Scratch} reaches $5/30$ loaded-stair summits versus $0/30$ for \texttt{PPO} and keeps $30/30$ uniform-stair summits. Fixed-pool ablations show a tenfold lower actor learning rate cuts action-range violations $72.6\times$ and recovers $69.1\%\text{--}76.5\%$ of mean loss.
\end{abstract}

\section{Introduction}
\label{sec:intro}

Quadruped locomotion stacks pair perceptive nonlinear model-predictive control (NMPC) with whole-body quadratic programming (QP-WBC)~\cite{grandia2023perceptive,sleiman2021unified}, or deploy pre-trained neural policies over joint trackers~\cite{lee2020learning,miki2022learning,jenelten2024dtc}. Although robust nominally, frozen stacks degrade under localized mismatches---cross-solver drift, unmodeled eccentric payloads, or sub-perception stair riser shifts. Adapting within $4\text{--}12$ episodes (\mpcmr{}: $0.85\text{--}3.71\,\mathrm{min}$ scored $200\,\mathrm{Hz}$ walking) challenges residual RL~\cite{johannink2019residual,silver2018residual}: uncalibrated heads corrupt Generation-0 gaits, jitter excites slew and QP bounds, and runtime safety filters~\cite{ames2017control,wabersich2021predictive,phan2020simplex,shirwatkar2026shield} decouple proposals from consumed commands.

\begin{figure}[t]
\centering
\includegraphics[width=\columnwidth]{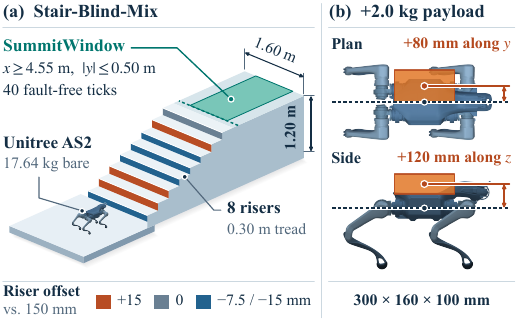}
\caption{Eight-step MPC-MR stair benchmark (shown on Stair-Blind-Mix) and $+2.0\,\mathrm{kg}$ eccentric payload geometry (static AS2 poses). Root gate, foot placement, support and stability must hold for 40 ticks. Load offsets are trunk-relative.}
\label{fig:task_scene}
\end{figure}

Recent online RL learns walking in minutes~\cite{bohlinger2025gait,levy2024ssrl} and leverages action chunking and decoupled horizons~\cite{li2025qchunking,li2026dqc,xu2026rlt,lu2026arise}, yet rarely combines multi-rate clocks, consumption auditing, and fixed-pool warm-start isolation. We make three contributions spanning the stair task (Fig.~\ref{fig:task_scene}) and two modular layers (Fig.~\ref{fig:architecture}):

\begin{enumerate}[leftmargin=1.2em, itemsep=0.3pt, topsep=1pt]
    \item \textbf{Shared Control Interface (\ecchunk{}):} A semi-Markov interface spanning multi-rate NMPC/QP-WBC (\mpcmr{}) and neural-PD (\npjr{}), decoupling horizon $C$, stride $E$, and TD span $n$, enforcing Gen-0 equivalence ($a_{\text{prop}} = a_{\text{ref}}$) under causal $\pislew$/Simplex guards, and logging a five-stage witness chain ($u_{\text{raw}}\to a_{\text{prop}}\to a_{\text{proj}}\to a_{\text{acc}}\to a_{\text{cons}}$).
    \item \textbf{Off-Policy vs.\ Proximal Learners:} \ecscac{} (grouped normalization, causal GRUs, Reference Dropout, cross-group attention, shifted-$\tanh$, piecewise $\bm{\rho}_{\text{norm}}$, Twin-Q) compared with flat TD3 and \texttt{Online-Chunk-PPO} as complete packages.
    \item \textbf{Multi-Stack Evidence and Warm-Start Mechanism:} Across \npjr{} transfer ($+120.58$; $+23.13$ reversal) and $2{,}461$ new \mpcmr{} episodes ($932$ blind, $869$ compound, $660$ mechanism), \ecscac{} and \texttt{PPO} retain $30/30$ uniform-stair summits ($0/180$ \ecscac{} QP stops) and $0.0\%$ blind/compound holdout trunk clipping (vs.\ $32.2\%\text{--}42.0\%$ TD3; dev training $18.9\% \to 0.08\%$, summits $5.6\% \to 38.9\%$). Fixed-pool ablations isolate unfreeze drift without new data and cut action-range violations $72.6\times$, recovering $69.1\%\text{--}76.5\%$ of mean loss.
\end{enumerate}

\section{Related Work}
\label{sec:related}

\subsection{Residual and Few-Minute Online Locomotion Adaptation}
Bounded residual policies atop analytical or learned controllers complement tabula-rasa training~\cite{johannink2019residual,silver2018residual,rudin2022learning,ankile2025resfit}. Legged hybrids refine footholds or joint targets over model trackers~\cite{gangapurwala2022rloc,jenelten2024dtc} or adapt rapidly via proprioceptive encoders and model-free learning~\cite{kumar2021rma,kostrikov2023demonstrating}. Recent online methods learn walking within minutes via stabilized off-policy critics~\cite{bohlinger2025gait}, semi-structured models~\cite{levy2024ssrl}, and multi-step on-policy updates~\cite{lei2024unio4}, alongside sim-to-online replay studies~\cite{as2026what}. Complementary to flat-ground hardware trials, we evaluate $4\text{--}12$-episode adaptation in PhysX over perceptive NMPC/QP-WBC and frozen neural-PD stacks under blind stair and payload shifts.

\subsection{Action Chunking, Temporal Decoupling, and Warm-Start Stability}
Action chunks curtail compounding errors~\cite{zhao2023learning,chi2023diffusion} and aid RL exploration~\cite{li2025qchunking}, grounded in semi-Markov decision processes and options~\cite{bradtke1995reinforcement,sutton1999between,bacon2017option}. Decoupled Q-Chunking separates actor/critic horizons~\cite{li2026dqc}; we separate planned horizon $C$, execution stride $E$, and TD span $n$ on controller clocks. Online fine-tuning explores human interventions~\cite{luo2024hilserl}, advantage or reference conditioning~\cite{amin2025recap,xu2026rlt,xiao2026pld}, and residual heads~\cite{ankile2025resfit}, while warm-start analyses examine replay resets and critic warmup~\cite{zhou2025wsrl,lu2026arise}. Unlike manipulation chunks, \ecchunk{} couples multi-rate groups to gait clocks and filters, while Sec.~\ref{sec:exp_warm} isolates unfreeze drift on a fixed replay pool.

\subsection{Hierarchical Control and Safety-Constrained RL}
Perceptive NMPC and QP-WBC excel on mapped obstacles~\cite{grandia2023perceptive,sleiman2021unified,bellicoso2018dynamic,ferreau2014qpoases}, but narrow margins under unmapped risers or payloads. Safety filters use barrier functions~\cite{ames2017control}, predictive filters~\cite{wabersich2021predictive,shirwatkar2026shield}, projections~\cite{dalal2018safe}, or Simplex recovery~\cite{phan2020simplex,yang2022safe}. Rather than learned backups~\cite{yang2022safe} or kinematic overrides~\cite{shirwatkar2026shield}, \ecchunk{} keeps the nominal stack intact, enforces coordinate-wise $\pislew$/Simplex bounds (without guaranteeing QP feasibility), and audits consumed commands.

\section{Problem Formulation and the \ecchunk{} Interface}
\label{sec:formulation}

\subsection{Event-Aligned Semi-Markov Decision Process}
We consider a quadruped under $200\,\mathrm{Hz}$ physics ($\Delta t = 0.005\,\mathrm{s}$) governed by a frozen nominal stack (\mpcmr{} or \npjr{}). Event-aligned block boundaries $k = 0,1,\dots$ partition elapsed time into $n_k$ mutually exclusive real-time sub-windows $i \in \{0,\dots,n_k - 1\}$ of tick counts $p_{k,i} \in \mathbb{Z}_{\ge 0}$ (empty sums $= 0$, empty products $= 1$). Concurrent multi-rate groups share one physics timeline, so discounting accumulates once over mutually exclusive sub-intervals rather than double-counting parallel groups. With nominal slot duration $T$ and rate $\lambda > 0$ ($\gamma = e^{-\lambda T}$), elapsed-time discounting~\cite{bradtke1995reinforcement,sutton1999between} preserves discounted return under repartitioning:
\begin{equation}
\label{eq:elapsed_discount}
d_{k,i} = \gamma^{p_{k,i}\Delta t / T} = e^{-\lambda p_{k,i}\Delta t}, \quad
r_{k,i} = \sum_{\ell=0}^{p_{k,i}-1} e^{-\lambda \ell \Delta t}\, r_{k,i,\ell},
\end{equation}
where $r_{k,i,\ell}$ is per-tick reward inside $(k,i)$, yielding block return $R_k$ and continuation factor $\Gamma_k$ on TD-eligible blocks:
\begin{equation}
\label{eq:block_return}
\begin{aligned}
R_k &= \sum_{i=0}^{n_k-1} \Big(\prod_{j=0}^{i-1} d_{k,j}\Big) r_{k,i}, \\
\Gamma_k &=
\begin{cases}
0, & \text{absorbing physical/QP failure},\\
\prod_{i=0}^{n_k-1} d_{k,i}, & \text{continuing with successor}.
\end{cases}
\end{aligned}
\end{equation}
Physical falls, non-foot contacts, and QP failures absorb ($\Gamma_k = 0$), continuing blocks bootstrap from realized pre-reset successors, and final blocks hitting the administrative time cap incur no failure penalty and are excluded from the TD loss (retained for evaluation). Returns are compared strictly within each controller.

\subsection{Controller-Agnostic \ecchunk{} and Decoupled $(C,E,n)$ Topologies}
All trials simulate the $12$-DOF \texttt{Unitree AS2} ($17.64\,\mathrm{kg}$ bare, torques $[50,50,75]\,\mathrm{N\cdot m}$ per leg, foot radius $0.028\,\mathrm{m}$) in $200\,\mathrm{Hz}$ GPU PhysX (\texttt{NVIDIA Isaac Sim 6.2.0}) with optional \texttt{ParametricPayload}. Separating planned horizon $C$ and execution stride $E$ (ticks) from TD span $n$ (blocks)~\cite{li2026dqc} unifies both stacks (Table~\ref{tab:interfaces}).

\begin{table}[t]
\centering
\caption{Shared \ecchunk{} Interface Across Controller Topologies}
\label{tab:interfaces}
\scriptsize
\setlength{\tabcolsep}{2.25pt}
\renewcommand{\arraystretch}{0.99}
\begin{tabular*}{\linewidth}{@{\extracolsep{\fill}}>{\raggedright\arraybackslash}p{0.173\columnwidth}>{\raggedright\arraybackslash}p{0.388\columnwidth}>{\raggedright\arraybackslash}p{0.392\columnwidth}@{}}
\toprule
\textbf{Interface} & \textbf{\mpcmr{}} & \textbf{\npjr{}} \\
\midrule
Controller & 100\,Hz OCS2 NMPC with perception, 200\,Hz 12-DOF QP-WBC & Frozen 50\,Hz neural policy, 200\,Hz PD ($k_p{=}[40,40,60]\,\mathrm{N\cdot m/rad}$) \\
State & $96\mathrm{D}$, no elevation (49D proprioception + 47D cursor) & $726\mathrm{D}$ ($237\mathrm{D}$ step incl.\ $187\mathrm{D}$ height scan + $489\mathrm{D}$ history/context) \\
Horizon / stride & $C{=}E{=}40$ ticks ($0.20\,\mathrm{s}$) & $C{=}E{=}20$ ticks ($0.10\,\mathrm{s}$) \\
\midrule
Action & $10\mathrm{D}$ stored, $\le 7$ active. \texttt{base} $[2,1]$, \texttt{body} $[2,2]$, \texttt{feet} $[1,4]$ & $60\mathrm{D}$ at one rate ($5$ slots $\times$ $12$ joint targets) \\
Slot ticks & $\{0,20\}$ for base and body, $\{0\}$ for $\le 1$ swing leg & $\{0,4,8,12,16\}$ ($1$ per $4$ ticks) \\
\midrule
Bounds & $v_x{\in}[0.19,0.31]\,\mathrm{m/s}$, $\Delta h{\in}[-15,25]\,\mathrm{mm}$, $\Delta\theta{\in}[\pm 0.06]\,\mathrm{rad}$, $h_{\text{sw}}{\in}[0,28]\,\mathrm{mm}$ & \texttt{Free-5}: $\pm[15,40,40]\,\mathrm{mrad}$ ($\times 1.5$ or $\times 2.0$ margin-capped) \\
Guard & Causal $\pislew$ with $\Delta v{\le}0.05\,\mathrm{m/s}$, $\Delta h{\le}0.02\,\mathrm{m}$, $\Delta\theta{\le}0.03\,\mathrm{rad/slot}$ & Slew $\pm[7.5,20,20]\,\mathrm{mrad/slot}$; Soft-$T$ + $15\,\mathrm{N\cdot m}$/$0.05\,\mathrm{rad}$ Simplex \\
Discount $\lambda$ & $0.1005\,\mathrm{s}^{-1}$ ($\gamma{=}0.99$ per $0.1\,\mathrm{s}$) & $0.500\,\mathrm{s}^{-1}$ ($\gamma{\approx}0.99$ per $0.02\,\mathrm{s}$) \\
\bottomrule
\end{tabular*}
\end{table}

\begin{figure*}[t]
\centering
\includegraphics[width=\textwidth]{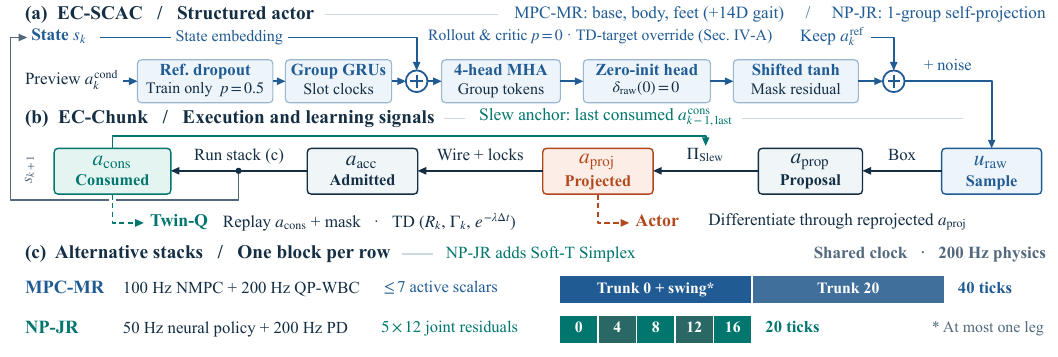}
\caption{(a) Reference dropout masks only the preview during training (rollout \& critic $p{=}0$, TD-target override in Sec.~IV-A). The additive reference is retained. (b) Actor updates use projected actions and Twin-Q uses consumed commands and masks. (c) Slot labels mark start ticks. Slew-limited axes inherit the last consumed command.\ifarxiv{ The return path carries state $s_{k+1}$. Attention mixes groups on \mpcmr{} and reduces to a self-projection on \npjr{}.}{}}
\label{fig:architecture}
\end{figure*}

\subsubsection{\mpcmr{} Multi-Rate Event-Synchronized Topology}
The model-based stack pairs $100\,\mathrm{Hz}$ C++17 perceptive OCS2 NMPC ($2.0\,\mathrm{s}$ horizon on the nominal stair map) with $200\,\mathrm{Hz}$ \texttt{qpOASES}~\cite{ferreau2014qpoases} QP-WBC (trot period $1.08\,\mathrm{s}$, nominal speed $0.25\,\mathrm{m/s}$, swing apex $0.05\,\mathrm{m}$). The RL learner is elevation-blind (OCS2 misses $\pm 15\,\mathrm{mm}$ riser shifts), observing $49\mathrm{D}$ proprioception plus $47\mathrm{D}$ causal cursor states. Each $40$-tick block ($C = E = 40$, $0.20\,\mathrm{s}$; default $n = 1$, $n = 3$ in Sec.~\ref{sec:exp_warm}) updates \texttt{base} $v_x$ ($1\mathrm{D}$) and \texttt{body} $(\Delta h,\Delta\theta)$ ($2\mathrm{D}$) at $\{0,20\}$ and selects at tick~$0$ at most one earliest eligible swing leg (alternating diagonal ties) for unilateral clearance $h_{\text{sw},l}$ ($\le 7$ active scalars per block). Across $12$ training episodes per seed at $200\,\mathrm{Hz}$ ($12{,}000\,\text{ticks/min}$), mean post-entry scored walking spans $0.85\text{--}3.71\,\mathrm{min}$ ($3.80\,\mathrm{min}$ scored cap; including approach prefix, the $12$-episode native design cap is $4.49\,\mathrm{min}$ [$53{,}892$ ticks], reached on uniform stairs, with longest chains $3.95\,\mathrm{min}$ on \texttt{Mix} and $3.21\,\mathrm{min}$ on \texttt{Rev}; excluding evaluation and update wall clock).

\subsubsection{\npjr{} Single-Rate Joint-Space Topology}
To test portability, \ecchunk{} wraps a frozen $50\,\mathrm{Hz}$ neural policy ($12.26\,\mathrm{M}$ MuJoCo~\cite{todorov2012mujoco} steps) ported zero-shot to $200\,\mathrm{Hz}$ PhysX PD ($k_p = [40, 40, 60]\,\mathrm{N\cdot m/rad}$, $k_d = [2, 2, 3]\,\mathrm{N\cdot m\cdot s/rad}$), mapping $726\mathrm{D}$ state ($237\mathrm{D}$ step with a $187\mathrm{D}$ local sensor-minus-terrain height-difference scan plus $489\mathrm{D}$ history/context/drift) to $5 \times 12 = 60\mathrm{D}$ joint residuals ($C = E = 20$, $0.10\,\mathrm{s}$). $+Y$ adaptation runs $4$ generations ($32$ windows, $0.32\text{--}0.53\,\mathrm{min}$) and $-Y$ reversal runs $2$ generations ($16$ windows, $0.16\text{--}0.27\,\mathrm{min}$). Dense stair rewards combine forward and command-corrected climb against drift, attitude, slip, torque, non-foot force, soft margins, and time ($+1.0$ summit; $-2.5$ failure); corridor rewards penalize velocity, lateral, yaw, torque, and rest motion ($-5.0$ failure)\ifarxiv{ (Appendix~\ref{app:rewards})}{}.

\subsection{Causal Box-Slew Projection and Consumption Witness Chain}
Let $a_{\text{prop},k,i} \in [a_{\min},a_{\max}]$ be the box-bounded proposal at slot $i$, and $\bm{\Delta}_{\max} \in [0,+\infty]^{d}$ per-slot slew caps anchored at $a_{\text{proj},k,-1} \equiv a_{k-1,\text{last}}^{\text{cons}} \in [a_{\min},a_{\max}]$. On slew-limited axes, the in-box anchor guarantees nonempty intersection by induction, so causal $\pislew(a_{\text{prop},k}, a_{k-1,\text{last}}^{\text{cons}})$ yields:
\begin{equation}
\label{eq:causal_slew}
\begin{aligned}
L_{k,i} &= \max(a_{\min},\, a_{\text{proj},k,i-1}-\bm{\Delta}_{\max}), \\
U_{k,i} &= \min(a_{\max},\, a_{\text{proj},k,i-1}+\bm{\Delta}_{\max}), \\
a_{\text{proj},k,i} &= \operatorname{clip}(a_{\text{prop},k,i},\; L_{k,i},\; U_{k,i}).
\end{aligned}
\end{equation}
Single-slot \texttt{feet} axes ($N_{\text{feet}} = 1$, no cross-block inheritance) set $\Delta_{\max,\text{feet}} = +\infty$ and enforce only $[0,+0.028]\,\mathrm{m}$. On \npjr{}, \texttt{Free-5} bounds joint increments inside PD margins alongside a runtime Soft-$T$ Simplex monitor~\cite{phan2020simplex}. Every block logs a \textbf{five-stage witness chain}:
\begin{equation}
\label{eq:witness_chain}
u_{\text{raw}} \to a_{\text{prop}} \to a_{\text{proj}} = \pislew(a_{\text{prop}}) \to a_{\text{acc}} \to a_{\text{cons}},
\end{equation}
separating exploratory sample $u_{\text{raw}}$, box proposal $a_{\text{prop}}$, pre-wire projected command $a_{\text{proj}}$, slot-admitted command $a_{\text{acc}}$ (after wire quantization and braking/clearance locks), and verified \emph{consumed command} $a_{\text{cons}}$ over completed physics steps ($0/10{,}718$ value differences versus $a_{\text{acc}}$; $0.09\%$ mask differences $M_k^{\text{cons}} \subseteq M_k$ on mid-block stops), distinct from $s_{k+1}$ and $R_k$.

\section{Structured Off-Policy and Proximal Learners on \ecchunk{}}
\label{sec:method}

We instantiate \ecscac{} (Fig.~\ref{fig:architecture}) alongside flat off-policy and proximal baselines atop \ecchunk{}; all representation, parameterization, and optimizer choices below belong strictly to the learner layer.

\subsection{Grouped Normalization, Multi-Rate Encoder, and Reference Dropout}
\ecscac{} fits empirical state statistics ($\sigma_{\min}^{\text{obs}} = 10^{-2}$, $5 \times 10^{-2}$ angular-rate/clock, $\sigma_{\min}^{\text{act}} = 10^{-2}$ on \mpcmr{}; $\sigma_{\min}^{\text{obs}} = 10^{-3}$, $\sigma_{\min}^{\text{act}} = 10^{-5}$ on \npjr{}) strictly on training rollouts while keeping masks, locks, and slot clocks at unit scale, plus a dedicated normalizer for dynamic previews $a_k^{\text{cond}}$. The encoder ($W = 32$) forms $h_s = \operatorname{SiLU}(W_s\hat{s}_k + b_s) \in \R^{32}$ and applies a per-group causal GRU~\cite{cho2014learning} across slots $i \in \{0,\dots,N_g - 1\}$ (start tick $\tau_{g,i} \in \{0,\dots,C - 1\}$):
\begin{equation}
\label{eq:encoder}
\begin{aligned}
\hat{c}^{\text{slot}}_{g,i} &= \operatorname{SiLU}\!\big(W_g[m^{\text{drop}}_{k}\odot\hat{a}^{\text{cond}}_{g,i},\tau_{g,i}/C] + b_g\big), \\
e_{g,0:N_g-1},\, u_g &= \operatorname{GRU}_g\!\big(\hat{c}^{\text{slot}}_{g,0:N_g-1}\big),
\end{aligned}
\end{equation}
where sample-level Bernoulli \textbf{Reference Dropout} $m^{\text{drop}}_{k} \in \{0,1\}$ (broadcast $(B,1,1)$, $p_{\text{drop}} = 0.5$) masks only dynamic preview $a_k^{\text{cond}}$, never additive $a_k^{\text{ref}}$. Rollouts and critic encoders are always dropout-free; standard learners apply $p_{\text{drop}} = 0.5$ on actor updates ($0$ on TD targets), whereas Sec.~\ref{sec:exp_warm}'s three-arm and LR studies also use $p_{\text{drop}} = 0.5$ on TD-target proposals. \mpcmr{} adds a context-only $14\mathrm{D}$ \texttt{gait} group. Residualized tokens $\tilde{u}_g = u_g + h_s$ enter $4$-head self-attention~\cite{vaswani2017attention} with LayerNorm to form $c_g \in \R^{32}$ (coupling \texttt{base}, \texttt{body}, \texttt{feet} on \mpcmr{}; residual self-projection on \npjr{}).

\subsection{Zero-Initialized Directional Map and One-Sided Gradient Flow}
Let $\rho_- = a_{\text{ref}} - a_{\min}$ and $\rho_+ = a_{\max} - a_{\text{ref}}$. To guarantee Generation-0 equivalence ($a_{\text{prop}} = a_{\text{ref}}$ without noise), each group head maps $[e_{g,i}, h_s, c_g]$ through $32$ $\operatorname{SiLU}$ units to logit $z_{g,i} \in \R^{|A_g|}$ ($W_{\text{out}} = 0, b_{\text{out}} = 0$). With half-span $\rho = (\rho_- + \rho_+)/2$ and shift $b_\rho = \frac{1}{2}\ln(\rho_-/\rho_+)$ for two-sided axes:
\begin{equation}
\label{eq:dir_bounds}
\delta_{\text{raw}}(z) =
\begin{cases}
\rho(\tanh(z{+}b_\rho) - \tanh(b_\rho)), &\!\!\!\! \rho_-,\rho_+{>}0,\\
\rho_+ \tanh(z), &\!\!\!\! \rho_-{=}0,\rho_+{>}0.
\end{cases}
\end{equation}
Both give $\delta_{\text{raw}}(0) = 0$ with positive zero-point slope: $\delta'_{\text{raw}}(0) = \frac{2\rho_-\rho_+}{\rho_-+\rho_+} > 0$ ($18.75\,\mathrm{mm}$ height $[-15,25]\,\mathrm{mm}$) and $\rho_+ > 0$ ($28\,\mathrm{mm}$ swing $[0,28]\,\mathrm{mm}$), though zero output weights block the first backward pass to upstream layers. With $a_{\text{raw}} = a_{\text{ref}} + M \odot \delta_{\text{raw}}(z)$, rollouts sample $u_{\text{raw}}$ ($\sigma_{\text{collect}}$) and set $a_{\text{prop}} = \Pi_{[a_{\min},a_{\max}]}(u_{\text{raw}})$. Ordinary clamping (no straight-through estimator) has zero gradient outside $[a_{\min},a_{\max}]$; at unilateral boundaries, symmetric noise enters the feasible half-space with probability $1/2$ while causal slew anchors keep cross-slot gradient flow. With piecewise scale $\rho_{\text{norm},j}$ ($\rho_{+,j}$ if $\rho_{-,j} = 0$, else $(\rho_{-,j} + \rho_{+,j})/2$; $28\,\mathrm{mm}$ swing, $20\,\mathrm{mm}$ height):
\begin{equation}
\label{eq:rho_norm}
\tilde{\delta}(a_k;M_k) = M_k\odot(a_k - a_k^{\text{ref}})/\bm{\rho}_{\text{norm}}.
\end{equation}

\subsection{Consumption-Aligned Twin-Q and Differentiable Projected Updates}
\label{sec:method_critic}
Twin critics $Q_{\psi_1}, Q_{\psi_2}$ use independent encoders conditioned on $a^{\text{cond}}$ and evaluate $\tilde{\delta}(a_k^{\text{cons}};M_k^{\text{cons}})$ (\mpcmr{}: Huber $\delta_{\text{H}} = 1.0$; \npjr{}: MSE). With online actor $a_{\text{online}} = \pi_\theta(s_{k+1},a_{k+1}^{\text{cond}},\tau,M_{k+1})$, $\epsilon' \sim \mathcal{N}(0,I)$, and $\sigma_{\text{targ}} = 0.10$, the semi-Markov Clipped Double-Q target~\cite{fujimoto2018addressing} on continuing blocks is:
\begin{equation}
\label{eq:td_target}
\begin{aligned}
\tilde{a}_{\text{targ}} &= \Pi_{[a_{\min},a_{\max}]}\!\big(a_{\text{online}} + M_{k+1}^{\text{ctrl}}\odot(\sigma_{\text{targ}}\bm{\rho}_{\text{norm}}\odot\epsilon')\big), \\
\tilde{a}_{\text{proj}}^{\prime} &= \pislew\!\big(\tilde{a}_{\text{targ}},\, a_{k,\text{last}}^{\text{cons}}\big), \\
\hat{a}_{\text{cons}}^{\prime} &= M_{k+1}^{\text{ctrl}}\odot\tilde{a}_{\text{proj}}^{\prime} + (1 - M_{k+1}^{\text{ctrl}})\odot a_{k+1}^{\text{cons}}, \\
y_k &= R_k + \Gamma_k \min_{j=1,2} Q_{\bar{\psi}_j}\!\big(s_{k+1},\; \tilde{\delta}(\hat{a}_{\text{cons}}^{\prime}; M_{k+1}),\; a^{\text{cond}}_{k+1}\big),
\end{aligned}
\end{equation}
where $a_{k,\text{last}}^{\text{cons}}$ is carried in $s_{k+1}$ and $M_{k+1}^{\text{ctrl}} \subseteq M_{k+1}$ projects controllable axes while keeping $a_{k+1}^{\text{cons}}$ on locked ones (on open stairs, $M_{k+1}^{\text{ctrl}} = M_{k+1}$). Absorbing blocks ($\Gamma_k = 0$) bypass successor evaluation; administrative cap blocks are excluded from TD loss. Polyak averaging ($\tau_{\text{P}} = 0.01$) updates only $\bar{\psi}_{1,2}$ to avoid target-actor lag; Arm~B in Sec.~\ref{sec:exp_warm} tests $(n,\tau_{\text{P}}) = (3,0.05)$ ($m' \le 3$).

Actor updates draw $\tilde{a}_\theta = a_{\text{raw}} + M \odot (\sigma_{\text{learn}}\bm{\rho}_{\text{norm}} \odot \epsilon)$ with $\epsilon \sim \mathcal{N}(0,I)$, clamp $\hat{a}_\theta = \Pi_{[a_{\min},a_{\max}]}(\tilde{a}_\theta)$, and project causally via $\hat{a}_{\text{proj},\theta} = \pislew(\hat{a}_\theta, a_{k-1,\text{last}}^{\text{cons}})$. Over minibatch $B$, $\theta$ minimizes $\mathcal{L}_\pi(\theta)$ with reference anchoring ($\beta$) and unilateral pullback ($\lambda_{\text{uni}}$), using $Z_{\text{act}} = |B|$ on \mpcmr{} ($\max(1,\sum_{b\in B}\|M_b\|_1)$ on \npjr{}) and $\bar{N}_{\text{uni}} = \max(1,\sum_{b\in B}\|\mathbf{1}_{\text{uni},b}\|_1)$ ($\mathbf{1}_{\text{uni},b} = M_b \odot \mathbf{1}_{\{\rho_- = 0\}}$):
\begin{equation}
\label{eq:actor_loss}
\begin{aligned}
\mathcal{L}_\pi(\theta) &= -\mathbb{E}_{b\in B}\!\Big[\min_{j=1,2}Q_{\psi_j}\!\big(s_b,\tilde{\delta}(\hat{a}_{\text{proj},\theta,b};M_b),a^{\text{cond}}_b\big)\Big] \\
&\; + \frac{\beta}{Z_{\text{act}}}\sum_{b\in B}\Big\|\frac{M_b\odot(\tilde{a}_{\theta,b}-a_{\text{ref},b})}{\bm{\rho}_{\text{norm}}}\Big\|_2^2 \\
&\; + \frac{\lambda_{\text{uni}}}{\bar{N}_{\text{uni}}}\sum_{b\in B}\big\|\mathbf{1}_{\text{uni},b}\odot\min(0,\tilde{a}_{\theta,b}-a_{\text{ref},b})\big\|_2^2.
\end{aligned}
\end{equation}
Masked regularizers vanish when their count is zero (only unilateral pullback vanishes on \npjr{}); anchoring uses normalized residuals while pullback uses physical meters ($\lambda_{\text{uni}} = 0.01$). Both stacks use Adam ($3 \times 10^{-4}$, batch $64$, $50/50$ newest/replay): \mpcmr{} runs $40/20$ updates per $4$-episode generation ($\beta = 0.005$, $\sigma_{\text{collect}} = 0.04$, $\sigma_{\text{learn}} = 0.10$, adaptive $5\times$-median clip); \npjr{} runs $440/220$ per $8$-window generation ($\beta = 0.01$, $\sigma_{\text{collect}} = \sigma_{\text{learn}} = 0.10$, unclipped or $\ell_2$ clip $1.0$).

\subsection{Complete Learning Packages Sharing the \ecchunk{} Interface}
Online \mpcmr{} arms share the $4$-episode-per-generation budget, $96\mathrm{D}$ state, $10\mathrm{D}$ action topology ($\le 7$ active scalars per block), mask $M$, box $[a_{\min},a_{\max}]$, and $\pislew{}$ guard: \textbf{\texttt{Flat-TD3-Proposal}} and \textbf{\texttt{Flat-TD3-Accepted}} ($128 \times 128$ MLPs, fixed physical scales, zero-init linear scaling plus clamp, $40/20$ updates, $\tau_{\text{P}} = 0.005$, delay $2$, $\sigma_{\text{collect}} = 0.04$; critics on $a_{\text{prop}}$ vs.\ $a_{\text{acc}}$); and \textbf{\texttt{Online-Chunk-PPO}}~\cite{schulman2017proximal} (same flat actor, pre-projection Gaussian $\sigma_0 = 0.10$, $128 \times 128$ critic, $4$ epochs [$12\text{--}20$ steps], elapsed-time GAE~\cite{schulman2016high} $0.95$, clip $0.2$). Because modules co-vary, we benchmark \emph{complete packages}\ifarxiv{ (Appendix~\ref{app:hyperparams})}{}, while Pillar~2 isolates proposal versus consumed alignment.

\section{Experimental Setup and Empirical Evaluation}
\label{sec:experiments}

We evaluate \ecchunk{} and its learners across cross-solver \npjr{} adaptation and $2{,}461$ newly captured \mpcmr{} episodes: $932$ dual-stair blind, $869$ compound-campaign ($39$ pre-gate plus $830$ new factorial; $1{,}104$ factorial and $1{,}143$ total logical including $274$ reused from \texttt{Stair-Blind-Mix}), and $660$ warm-start mechanism episodes ($380 + 240 + 40$)\ifarxiv{ (Appendices~\ref{app:stairs}--\ref{app:warm_mechanism})}{}. Per seed on \mpcmr{}, $S_g = (h_0 + h_1)/2$ and $M_g = \min(h_0,h_1)$ summarize highest riser front crossed $h_e \in \{0,\dots,8\}$ across two holdout entries ($n = 5$ paired seeds; deterministic controls descriptive).

\subsection{Pillar 1: Cross-Solver Transfer and Payload Reversal on \npjr{}}
\label{sec:exp_npjr}

Porting the frozen $50\,\mathrm{Hz}$ MuJoCo policy zero-shot onto $200\,\mathrm{Hz}$ PhysX on bare \texttt{Unitree AS2} ($17.64\,\mathrm{kg}$) yields cross-solver drift $y_{\text{end}} = +0.1945\,\mathrm{m}$ and $\psi_{\text{end}} = +0.1120\,\mathrm{rad}$ at $v_x = 0.2424\,\mathrm{m/s}$ (RMSE $0.0172\,\mathrm{m/s}$, torque headroom $37.45\,\mathrm{N\cdot m}$). Adding a rigid $+5.5\,\mathrm{kg}$ payload at $[0.035,+0.16,0.10]\,\mathrm{m}$ adds $\Delta v_x = -0.00611\,\mathrm{m/s}$ and $\Delta\psi_{\text{end}} = +0.0306\,\mathrm{rad}$ ($\psi_{\text{end}} = +0.1426\,\mathrm{rad}$). On $+Y$, learners run $4$ generations ($4$ seeds; $32$ windows of $0.6\text{--}1.0\,\mathrm{s}$ active control: $24$ training and $8$ risk-probe, with the $8$ Gen-1 windows shared across structured/BC, plus $4$ dev/gen, $0.32\text{--}0.53\,\mathrm{min}$); under $-Y$ reversal ($y = -0.16\,\mathrm{m}$), online arms run $16$ windows over $2$ generations ($0.16\text{--}0.27\,\mathrm{min}$). Causal dead-reckoning gives $2\mathrm{D}$ drift in $726\mathrm{D}$ while global pose is reserved for oracle \texttt{Command-PI}; \texttt{Static-Trim} and \texttt{Command-PI} tune on a disjoint $24$-window plus dev budget before testing on $4 \times 6 = 24$ blind windows per arm.

\begin{table}[t]
\centering
\caption{Pillar 1 (\npjr{}). $5.5\,\mathrm{kg}$ Load Adaptation and Reversal ($24$ blind windows/arm, $\Delta J$ vs.\ \texttt{Frozen})}
\label{tab:npjr}
\scriptsize
\setlength{\tabcolsep}{1.68pt}
\renewcommand{\arraystretch}{1.0}
\begin{tabular*}{\linewidth}{@{\extracolsep{\fill}}llrc@{}}
\toprule
\textbf{Regime} & \textbf{Method} & \textbf{$\Delta J$} & \textbf{Protective stops} \\
\midrule
\multirow{7}{*}{\begin{tabular}[c]{@{}l@{}}$+Y$\\($+0.16\,\mathrm{m}$)\end{tabular}}
 & \texttt{Frozen} (Base Policy) & $0.00$ & $0/24$ \\
 & \texttt{Chunk-BC} & $+4.40$ & $0/24$ \\
 & \texttt{EC-SCAC} (Grad-Clip) & $+61.80$ & $0/24$ \\
 & \texttt{Single-Step-AC} (1 cmd) & $+63.11$ & $0/24$ \\
 & \texttt{Static-Trim} (Calibrated) & $+84.44$ & $0/24$ \\
 & \textbf{\ecscac{}} (Nominal) & $\mathbf{+120.58}$ & $0/24$ \\
 & \texttt{Command-PI} (Oracle, ref.\ only) & $+149.95$ & $0/24$ \\
\midrule
\multirow{6}{*}{\begin{tabular}[c]{@{}l@{}}$-Y$\textsuperscript{*}\\($-0.16\,\mathrm{m}$)\end{tabular}}
 & \texttt{Zero-Shot} (from $+Y$) & $-112.40$ & $1/24$ \\
 & \texttt{Static-Trim-Transfer} & $-35.34$ & $0/24$ \\
 & \texttt{Warm-Start} ($+Y$ checkpoint) & $-27.99$ & $3/24$ \\
 & \texttt{Frozen} (Base Policy) & $0.00$ & $0/24$ \\
 & \textbf{\ecscac{} \texttt{From-Scratch}} & $\mathbf{+23.13}$ & $0/24$ \\
 & \texttt{Command-PI-Transfer} & $+102.45$ & $0/24$ \\
\bottomrule
\end{tabular*}
\par\vspace{1.9pt}\noindent\parbox{\linewidth}{\scriptsize\raggedright \textsuperscript{*}For $-Y$, dev selection chose \texttt{Grad-Clip} ($\ell_2$ limit $1.0$). Neither candidate passed the legacy TD-stability gate. \texttt{Warm-Start} transfers $+Y$ weights and normalizer statistics only, with no $+Y$ replay.}
\end{table}

Nominal unclipped \ecscac{} achieves $+120.58$ return gain ($0/24$ protective stops) on $+Y$---$1.91\times$ \texttt{Single-Step-AC} ($+63.11$) and $80.4\%$ of odometry-oracle \texttt{Command-PI} ($+149.95$; Table~\ref{tab:npjr}). Under $-Y$ sign reversal (evaluated with the dev-selected \texttt{Grad-Clip} config, which scored $+61.80$ on $+Y$), \texttt{Zero-Shot} drops to $-112.40$ ($1/24$ stop) and \texttt{Warm-Start} (loading weights and normalizer statistics only from the $+Y$ checkpoint, with no $+Y$ replay) finishes at $-27.99$ ($3/24$ stops). Resetting to zero-initialized residuals and training \ecscac{} \texttt{From-Scratch} for $2$ generations recovers to $+23.13$ ($0/24$ stops) toward oracle \texttt{Command-PI-Transfer} ($+102.45$).

\subsection{Pillar 2: Non-Uniform Staircase Development and Ablations (\mpcmr{})}
\label{sec:exp_dev}

On \mpcmr{}, $8$-step staircases measure $1.60\,\mathrm{m}$ wide ($0.30\,\mathrm{m}$ tread, $0.15\,\mathrm{m}$ nominal riser, $1.20\,\mathrm{m}$ climb, top landing at $x = 4.40\,\mathrm{m}$) with zero-sum offsets ($\sum\Delta h_i = 0$, $|\Delta h_i| \le 15\,\mathrm{mm}$; Fig.~\ref{fig:stair_profiles}). After crossing $x_{\text{root}} \ge 4.40\,\mathrm{m}$, a verified \texttt{SummitWindow} requires $40$ fault-free ticks ($0.20\,\mathrm{s}$) with $x_{\text{root}} \ge 4.55\,\mathrm{m}$, $|y_{\text{root}}| \le 0.50\,\mathrm{m}$, $-g_{b,z} \ge 0.85$, $\|\bm{v}\| \le 0.8\,\mathrm{m/s}$, $\|\bm{\omega}\| \le 1.5\,\mathrm{rad/s}$, all feet within $x_{\text{foot}} \ge 4.42\,\mathrm{m}$, $|y_{\text{foot}}| \le 0.77\,\mathrm{m}$, $z_{\text{foot}} \in [1.178,1.388]\,\mathrm{m}$ ($[1.168,1.288]\,\mathrm{m}$ when $F_l \ge 0.5\,\mathrm{N}$), and all legs supporting\ifarxiv{ (Appendix~\ref{app:rewards})}{}. Step~$8$ alone does not qualify, and latching grants $+1.0$ once without stopping. Training uses $(1.34,0.00,681)$ and $(1.30,+0.05,701)$; holdouts shift to $(1.32,-0.03,721)$ and $(1.29,+0.03,741)$.

Zero-initialized heads match \texttt{Nominal} tick-for-tick (Table~\ref{tab:dev_ablation}). Source climbing on \texttt{Dev-1+2} hits $32.5\%$ summits ($17.5\%$ QP stops), yet zero-shot \texttt{Stair-Calib} transfer drops to $1.4/8$ worst-entry steps under phase shift. Under shared $\pislew$ ($s_0..s_2$, Gen.~2--4, $N = 36$), \ecscac{} cuts trunk clipping from $18.9\%$ to $0.08\%$ while raising training summits sevenfold ($5.6\% \to 38.9\%$). Consumed versus proposal critic alignment both reach $14/36$ ($0.09\%$ mask difference), so we retain consumption alignment for witness traceability.

\begin{figure}[t]
\centering
\includegraphics[width=\columnwidth]{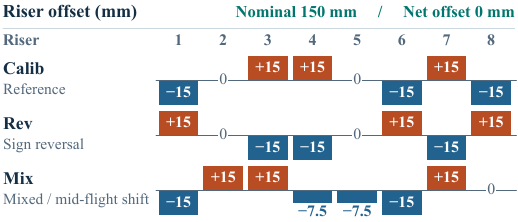}
\caption{Riser offsets from $150\,\mathrm{mm}$ at fixed total rise ($1.20\,\mathrm{m}$). \texttt{Rev} negates the calibration offsets. \texttt{Mix} matches the first riser but falls from $+15$ to $-7.5\,\mathrm{mm}$ between risers 3 and 4.}
\label{fig:stair_profiles}
\end{figure}

\begin{table}[t]
\centering
\caption{Pillar 2 (\mpcmr{}): Equivalence Gates and Paired Ablations}
\label{tab:dev_ablation}
\scriptsize
\setlength{\tabcolsep}{1.0pt}
\renewcommand{\arraystretch}{0.99}
\begin{tabular*}{\linewidth}{@{\extracolsep{\fill}}lcc@{}}
\toprule
\textbf{Protocol} & \textbf{Metric} & \textbf{Outcome} \\
\midrule
Zero head (Cal/Rev/Mix) & Tick parity & Exact ($747/1{,}927/1{,}719$) \\
Source (\texttt{Dev-1+2}, $5$ seeds) & $80$ train episodes & $26/80$ ($32.5\%$) summits \\
Zero-Shot (\texttt{Stair-Calib}) & Worst entry & $1.4/8$ mean (phase shift) \\
\midrule
\textbf{Paired ($s_0..s_2$, Gen.~2--4)} & \textbf{Train summits} & \textbf{Trunk clip\textsuperscript{*}} \\
\textbf{\ecscac{}} (structured) & $\mathbf{14/36}$ ($\mathbf{38.9\%}$) & $\mathbf{0.08\%}$ ($8/10{,}661$) \\
\texttt{Flat-TD3-Accepted} & $2/36$ ($5.6\%$) & $18.9\%$ ($1{,}048/5{,}554$) \\
\midrule[0.3pt]
\multicolumn{3}{@{}l@{}}{Consumed vs.\ proposed ($n{=}36$): both $14/36$, $0.09\%$ mask difference.} \\
\bottomrule
\end{tabular*}
\par\vspace{1.9pt}\noindent\parbox{\linewidth}{\scriptsize\raggedright \textsuperscript{*}Finite-slew trunk $\pislew$ ($a_{\text{prop}}{\to}a_{\text{proj}}$, max flat $0.051$). All active coordinates including $h_{\text{sw}}{\ge}0$ box ($u_{\text{raw}}{\to}a_{\text{proj}}$): $2.0\%$ ($220/11{,}215$) vs.\ $18.0\%$ ($1{,}057/5{,}881$).}
\end{table}

\subsection{Pillar 3: Few-Episode Blind Holdout Adaptation (\mpcmr{})}
\label{sec:exp_blind}

{\looseness=-1 Blind adaptation runs $466$ valid episodes on each of \texttt{Stair-Blind-Rev} and \texttt{Stair-Blind-Mix} ($932/932$ across $937/960$ launches, $5$ archived pre-start attempts, $0/16$ retries; $1{,}492{,}024$ scored ticks $= 124.34\,\mathrm{min}$). Each stair evaluates $2$ \texttt{Nominal}, $2$ \texttt{Zero-Head}, $2$ \texttt{Static-Trim} (\texttt{Stair-Calib}), $10$ \texttt{EC-SCAC-Warm} Gen-0 episodes, and $5$ learners $\times 5$ seeds $\times (12$ training and $6$ holdout$)$ episodes ($3$ generations $\times 4$ training episodes/seed; $1.70\text{--}2.21\,\mathrm{min}$ scored walking/seed on \texttt{Rev}, $1.12\text{--}1.87\,\mathrm{min}$ on \texttt{Mix}). Learned inference enumerates all $5^5 = 3{,}125$ paired-seed cluster bootstraps ($95\%$ CIs) and $32$ sign flips ($p_{\min} = 0.0625$; pooled contrasts average stairs within seed first).\par}

\begin{table*}[t]
\centering
\caption{Pillar 3 (\mpcmr{}). Blind stairs, $932$ valid episodes ($n=5$ paired seeds for learners, fixed controls descriptive)}
\label{tab:blind_holdout}
\scriptsize
\setlength{\tabcolsep}{1.3pt}
\renewcommand{\arraystretch}{1.05}
\ifdefined\XeTeXversion\ifarxiv{\renewcommand{\arraystretch}{1.13}}{}\fi
\begin{tabular*}{\linewidth}{@{\extracolsep{\fill}}lccrcccrcccrc@{}}
\toprule
& \multicolumn{4}{c}{\textbf{\texttt{Stair-Blind-Rev} ($466$ episodes)}} & \multicolumn{4}{c}{\textbf{\texttt{Stair-Blind-Mix} ($466$ episodes)}} & \multicolumn{4}{c}{\textbf{Pooled ($932$ episodes)}} \\
\cmidrule(lr){2-5} \cmidrule(lr){6-9} \cmidrule(lr){10-13}
\textbf{Method} & $\bar{S}_3/\bar{M}_3$ & \shortstack{Holdout\\summit} & \shortstack{Train\\summit} & \shortstack{Trunk\\$\pislew$} & $\bar{S}_3/\bar{M}_3$ & \shortstack{Holdout\\summit} & \shortstack{Train\\summit} & \shortstack{Trunk\\$\pislew$} & $\bar{S}_3/\bar{M}_3$ & \shortstack{Holdout\\summit} & \shortstack{Train\\summit} & \shortstack{Trunk\\$\pislew$} \\
\midrule
\texttt{Nominal} & $5.50/5.00$ & $0.0\%$ ($0/2$) & --- & --- & $3.50/1.00$ & $0.0\%$ ($0/2$) & --- & --- & $4.50/3.00$ & $0.0\%$ ($0/4$) & --- & --- \\
\texttt{Static-Trim}\textsuperscript{*} & $5.50/5.00$ & $0.0\%$ ($0/2$) & --- & --- & $8.00/8.00$ & $100\%$ ($2/2$) & --- & --- & $6.75/6.50$ & $50.0\%$ ($2/4$) & --- & --- \\
\midrule
\texttt{Flat-TD3-Prop.} & $3.40/2.60$ & $6.7\%$ ($2$) & $10.0\%$ & $42.0\%$ & $1.80/1.20$ & $6.7\%$ ($2$) & $15.0\%$ & $34.6\%$ & $2.60/1.90$ & $6.7\%$ ($4$) & $12.5\%$ & $39.0\%$ \\
\texttt{Flat-TD3-Acc.} & $3.50/2.00$ & $6.7\%$ ($2$) & $11.7\%$ & $34.0\%$ & $1.40/1.20$ & $6.7\%$ ($2$) & $21.7\%$ & $32.6\%$ & $2.45/1.60$ & $6.7\%$ ($4$) & $16.7\%$ & $33.5\%$ \\
\texttt{EC-SCAC-Warm} & $3.90/2.80$ & $3.3\%$ ($1$)\textsuperscript{$\dagger$} & $11.7\%$ & $\mathbf{0.0\%}$ & $2.40/2.20$ & $\mathbf{23.3\%}$ ($7$)\textsuperscript{$\dagger$} & $\mathbf{36.7\%}$ & $\mathbf{0.0\%}$ & $3.15/2.50$ & $13.3\%$ ($8$)\textsuperscript{$\dagger$} & $\mathbf{24.2\%}$ & $\mathbf{0.0\%}$ \\
\textbf{\ecscac{}\texttt{-Scratch}} & $4.30/3.20$ & $10.0\%$ ($3$) & $\mathbf{23.3\%}$ & $\mathbf{0.0\%}$ & $\mathbf{2.60/2.40}$ & $\mathbf{23.3\%}$ ($7$) & $20.0\%$ & $\mathbf{0.0\%}$ & $3.45/2.80$ & $16.7\%$ ($10$) & $21.7\%$ & $\mathbf{0.0\%}$ \\
\texttt{Online-Chunk-PPO} & $\mathbf{7.00/6.40}$ & $\mathbf{26.7\%}$ ($8$) & $11.7\%$ & $\mathbf{0.0\%}$ & $2.20/1.00$ & $16.7\%$ ($5$) & $25.0\%$ & $\mathbf{0.0\%}$ & $\mathbf{4.60/3.70}$ & $\mathbf{21.7\%}$ ($13$) & $18.3\%$ & $\mathbf{0.0\%}$ \\
\bottomrule
\end{tabular*}
\par\vspace{1.9pt}\noindent\parbox{\linewidth}{\scriptsize\raggedright Gen.~3 scores, cumulative summits. Learner holdouts: Rev $/30$, Mix $/30$, pooled $/60$. Fixed controls show fractions. \textsuperscript{*}Trim on \texttt{Stair-Calib} ($-15\,\mathrm{mm}$ step~1), matching \texttt{Mix} on steps $1,3,6,7$. Entries: \texttt{Mix} $[8,8]$, \texttt{Rev} $[6,5]$. \textsuperscript{$\dagger$}\texttt{Warm} achieves $30.0\%$ zero-shot Gen-0 summits ($3/10$ per stair, $6/20$ pooled). Trunk $\pislew$ counts $a_{\text{prop}}{\to}a_{\text{proj}}$ rewrites across active finite-slew \texttt{base}$+$\texttt{body} coordinates normalized per arm's active slots; all-coordinate clipping also includes static $h_{\text{sw}}{\ge}0$ clamping ($\Delta_{\max,\text{feet}}{=}+\infty$; $1.8\%\text{--}2.1\%$ pooled in \ecscac{}, $1.3\%$ on $(M_1,T_1)$).}
\end{table*}

\begin{figure*}[t]
\centering
\includegraphics[width=\textwidth]{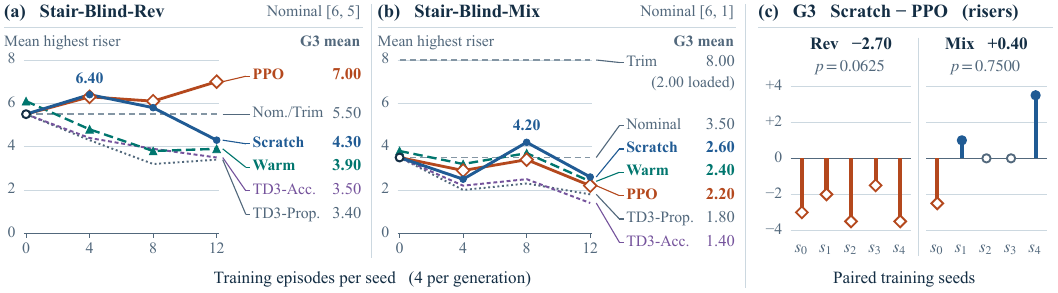}
\caption{Blind holdouts. (a,b) Mean highest riser over two entries and five seeds. At zero episodes, only Warm starts from the source policy. Other curves share the nominal reference. (c) Paired Gen.~3 step differences. Step~8 alone does not certify a summit. PPO leads on all five \texttt{Rev} seeds. On \texttt{Mix}, Scratch leads on two seeds and ties on two.\ifarxiv{ The fixed controls are descriptive. Scratch peaks after four episodes on \texttt{Rev} and eight on \texttt{Mix}.}{}}
\label{fig:blind_holdout}
\end{figure*}

Table~\ref{tab:blind_holdout} and Fig.~\ref{fig:blind_holdout} separate actuator compliance from optimizer stability. Static tuning is brittle: \texttt{Nominal} fails both stairs, while \texttt{Static-Trim} climbs bare \texttt{Mix} ($8.00/8.00$) matching \texttt{Stair-Calib} on steps $1,3,6,7$ and stalls on \texttt{Rev} ($0/2$). Across blind holdouts, \ecscac{} ($0/13{,}664$ \texttt{Scratch}, $0/12{,}002$ \texttt{Warm}) and \texttt{PPO} ($0/14{,}825$) incur $0.0\%$ finite-slew trunk clipping vs.\ $33.5\%\text{--}39.0\%$ for TD3, and \texttt{Scratch} attains $2.5\times$ TD3's pooled summits ($10/60$ vs.\ $4/60$; $\Delta\bar{S}_3 = +1.00$ $[-0.30,+2.65]$, $p = 0.3125$ vs.\ \texttt{Accepted}; $+0.85$, $p = 0.5000$ vs.\ \texttt{Proposal}).

{\looseness=-1 Meanwhile, \texttt{PPO} and \ecscac{} separate by nominal basin quality. On \texttt{Rev} ($[6,5]$), proximal clipping lifts \texttt{PPO} to $7.00/6.40$ ($0.30$-step regret, $1/5$ seeds), ahead of \texttt{Scratch} in $5/5$ seeds ($\Delta\bar{S}_3 = -2.70$ $[-3.40,-2.00]$, $p = 0.0625$ after \texttt{Scratch} peaks at $6.40$ with $2.30$ regret). On \texttt{Mix} ($[6,1]$), $5/5$ \texttt{PPO} seeds end at worst-entry step~$1$ ($2.20/1.00$), whereas \texttt{Scratch} peaks at $4.20$ (Gen.~2) and finishes highest among adaptive arms ($2.60/2.40$; $\Delta\bar{S}_3 = +0.40, p = 0.7500$; $\Delta\bar{M}_3 = +1.40$ from $s_4$). Pooled, \texttt{PPO} leads steps ($4.60$ vs.\ $3.45, p = 0.1250$), while \texttt{Warm} logs $30.0\%$ Gen-0 summits ($6/20$) and the top training summit rate ($24.2\%$). Within-seed holdout Spearman $\rho_S(Q_{\min}, G^{\text{MC}})$ hits $+0.442$ (\texttt{Scratch}) / $+0.325$ (\texttt{Warm}) on \texttt{Rev} vs.\ $-0.097$ / $+0.107$ on \texttt{Mix} despite $0.075\text{--}0.153$ Bellman MAE\ifarxiv{ (Appendix~\ref{app:budgets})}{}.\par}

\subsection{Pillar 4: Compound Eccentric Payload and Staircase Factorial}
\label{sec:exp_compound}

We run a $5$-seed $2 \times 2$ factorial on \mpcmr{} crossing mass ($M_0$: $17.64\,\mathrm{kg}$ vs.\ $M_1$: unmodeled $+2.0\,\mathrm{kg}$ box $[0.30,0.16,0.10]\,\mathrm{m}$ at $[0.0,+0.08,+0.12]\,\mathrm{m}$) and terrain ($T_0$: \texttt{Uniform-Stair} $0\,\mathrm{mm}$ vs.\ $T_1$: \texttt{Stair-Blind-Mix}): $869$ newly captured episodes ($39$ pre-gate and $830$ factorial across $871/905$ launches, $2$ archived errors, $0$ retries) plus $274$ read-only $(M_0,T_1)$ episodes ($1{,}104$ factorial, $1{,}143$ logical). Four pre-gates pass: bare equivalence ($1{,}719/1{,}719$ ticks from tick~$721$), unmodeled load isolation ($18$ links, $19.64$ vs.\ $17.64\,\mathrm{kg}$ URDF; flat approach matches before ticks $721/741$, followed by loaded nominal QP failures at ticks $1351/1381$), a $24$-point $M_1 + \texttt{Dev-2}$ grid locking \texttt{Static-MultiAxis} ($[-0.01\,\mathrm{m/s},+0.02\,\mathrm{rad},+0.01\,\mathrm{m}]$), and $10/10$ zero-head parity. Table~\ref{tab:compound} reports $\Delta_{\text{int}} = (\bar{S}_3(M_1,T_1)-\bar{S}_3(M_1,T_0))-(\bar{S}_3(M_0,T_1)-\bar{S}_3(M_0,T_0))$.

\begin{table}[t]
\centering
\caption{Pillar 4 (\mpcmr{}). $+2.0\,\mathrm{kg}$ load $\times$ stairs ($\bar{S}_3/\bar{M}_3$, $\Delta_{\text{int}}$ on $\bar S_3$). $n=5$ paired seeds, fixed controls descriptive}
\label{tab:compound}
\scriptsize
\setlength{\tabcolsep}{1.15pt}
\renewcommand{\arraystretch}{1.07}
\ifdefined\XeTeXversion\ifarxiv{\renewcommand{\arraystretch}{1.17}}{}\fi
\begin{tabular*}{\linewidth}{@{\extracolsep{\fill}}lccccc@{}}
\toprule
\textbf{Method} & $(M_0,T_0)$ & $(M_1,T_0)$ & $(M_0,T_1)$ & $(M_1,T_1)$ & $\Delta_{\text{int}}$\textsuperscript{$\ddagger$} \\
\midrule
\texttt{Nominal} & $8.00/8.00$ & $8.00/8.00$ & $3.50/1.00$ & $1.00/1.00$ & $-2.50$ \\
\texttt{Static-Trim}\textsuperscript{*} & $8.00/8.00$ & $8.00/8.00$ & $8.00/8.00$ & $2.00/2.00$ & $\mathbf{-6.00}$ \\
Static-MultiAxis\textsuperscript{$\dagger$} & $8.00/8.00$ & $8.00/8.00$ & $1.50/1.00$ & $1.50/1.00$ & $0.00$ \\
\midrule
\texttt{Flat-TD3-Prop.} & $5.10/2.40$ & $4.20/2.00$ & $1.80/1.20$ & $1.60/0.80$ & $+0.70$ \\
\texttt{Online-PPO} & $\mathbf{8.00/8.00}$ & $\mathbf{8.00/8.00}$ & $2.20/1.00$ & $1.10/1.00$ & $-1.10$ \\
\textbf{\ecscac{}-Scratch} & $\mathbf{8.00/8.00}$ & $\mathbf{8.00/8.00}$ & $\mathbf{2.60/2.40}$ & $\mathbf{2.60}/1.20$ & $0.00$ \\
\bottomrule
\end{tabular*}
\par\vspace{1.9pt}\noindent\parbox{\linewidth}{\scriptsize\raggedright \textsuperscript{*}Bare \texttt{Calib} trim. \textsuperscript{$\dagger$}$M_1 + \texttt{Dev-2}$ $3$-axis trim. \textsuperscript{$\ddagger$}Interaction 95\% CIs ($p$). \texttt{TD3} $[-1.80,+3.00]$ ($0.750$, $T_0$ drop $5.10 \to 4.20$); \texttt{PPO} $[-2.50,0.00]$ ($0.500$); \ecscac{} $[-1.70,+1.50]$ ($1.000$).}
\end{table}

\begin{figure*}[t]
\centering
\includegraphics[width=\textwidth]{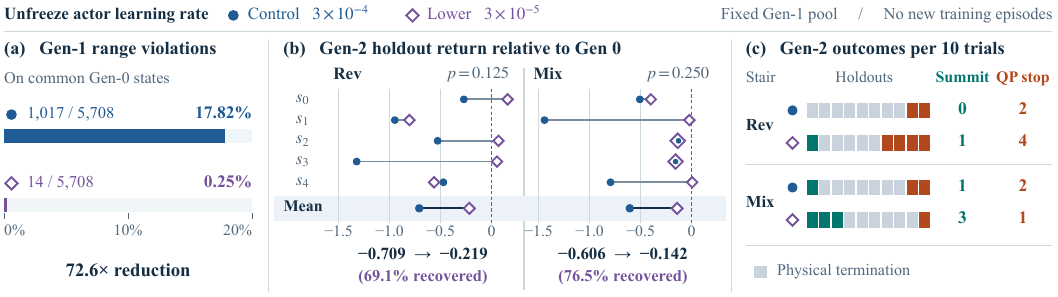}
\caption{First unfreeze at Gen.~2 on the fixed Gen.~1 pool (40/20 critic/actor updates). (a) Action-range violations drop $72.6\times$ ($17.82\%\to0.25\%$). (b) Recovery is relative to mean control loss. Paired $p$ values compare rates. (c) Each square denotes one holdout. Rev QP stops rise from $2/10$ to $4/10$. The control loses return on all ten seed--stair chains ($p=0.0625$ per stair).\ifarxiv{ The check counts coordinates outside Gen.~1 ranges on common Gen.~0 states, independently of physical guard events.}{}}
\label{fig:warm_mech}
\end{figure*}

Compound loading collapses bare-calibrated \texttt{Static-Trim} from $8.00/8.00$ to $2.00/2.00$ ($\Delta_{\text{int}} = -6.00$), drives \texttt{Nominal} to $1.00/1.00$, and stalls \texttt{Static-MultiAxis} at $1.50/1.00$ (Table~\ref{tab:compound}). On uniform stairs $T_0$ ($3.29\text{--}3.71\,\mathrm{min}$/seed), \texttt{Flat-TD3-Proposal} incurs $32.2\%\text{--}32.9\%$ trunk clipping and drops to $5.10$ and $4.20$, whereas \ecscac{}\texttt{-Scratch} and \texttt{PPO} preserve $0.0\%$ clipping, $0.00$ regret, and $30/30$ holdout summits per cell ($0/180$ \ecscac{} QP failures; $+2.90, p = 0.0625$ and $+3.80, p = 0.1250$ vs.\ \texttt{TD3}).

In the compound cell $(M_1,T_1)$ ($0.85\text{--}1.11\,\mathrm{min}$/seed), \texttt{PPO} logs $0/30$ holdout summits ($1.10/1.00$) and \texttt{Flat-TD3-Proposal} drops to $1.60/0.80$ ($34.2\%$ clipping, $0/10$ at Gen.~3). Conversely, \ecscac{}\texttt{-Scratch} keeps $0.0\%$ clipping ($0/4{,}788$), attains $5/30$ ($16.7\%$) verified holdout summits across $3/5$ seeds ($s_1,s_2,s_4$ in Gen.~2--3; $2/5$ at Gen.~3), and sustains $2.60$ mean steps ($\Delta\bar{S}_3 = +1.50$ $[-0.10,+3.10]$, $p = 0.3750$ vs.\ \texttt{PPO}; $\Delta_{\text{int}} = 0.00$, worst entry $2.40 \to 1.20$). Separately, in Gen.~2--3 of $(M_1,T_1)$ training, \ecscac{}\texttt{-Scratch} cuts training QP failures to $12.5\%$ ($5/40$) versus $27.5\%$ ($11/40$) for \texttt{PPO} and $30.0\%$ ($12/40$) for \texttt{Flat-TD3-Proposal}.

\subsection{Warm-Start and First-Unfreeze Mechanism Ablation (\mpcmr{})}
\label{sec:exp_warm}

To isolate why \texttt{EC-SCAC-Warm} drops after its $30.0\%$ zero-shot start, we run four controlled stages ($660$ new \mpcmr{} episodes, $0$ retries, plus $30$ CPU cells; Fig.~\ref{fig:warm_mech}\ifarxiv{, Appendix~\ref{app:warm_mechanism}}{}). First, across $7$ failure-conditioned chunks/stair $\times 5$ critics ($n = 35$ pairs/stair; pre-absorbing residual $+1.90/{+}1.99$), online critic bias $Q_{\text{online}} - G_{\text{next}}$ explains $86.4\%$ ($+2.010/+2.326$, \texttt{Rev}) and $91.1\%$ ($+2.170/+2.381$, \texttt{Mix}) of signed target overestimation versus $8.9\%\text{--}13.6\%$ target lag. Second, a $380$-episode ($240$ training and $140$ holdout) $2 \times 2$ screen tests Gen-1 Critic-only warmup ($40/0$ updates), preserving Gen.~0 ($3/10$ summits/stair) with $+0.497$ Gen-1 \texttt{Rev} main effect ($p = 0.0625$; unanchored $+0.451$); on \texttt{Mix} at Gen.~3, \texttt{Warm-CriticWarm} hits $4/10$ summits versus $0/10$ for \texttt{Warm-PriorAnchor}, $1/10$ for \texttt{Warm-CW+Anchor}, and $1/10$ for \texttt{Warm-Nominal} ($17$ pre-flush QP-ended holdouts reconstructed alongside $223/240$ native; $50$ historical training episodes in Gen.~2--3 lacked terminal absorbing flags pre-fix).

Third, a clean post-fix $240$-episode three-arm loop ($120/120$ native holdouts, $0$ missing flags, $50\%$ target dropout, $400/400$ shared Gen-2 critic batches) shows $(n,\tau_{\text{P}}) = (3,0.05)$ ($m' \le 3$) brings no consistent Gen-3 gain over $(1,0.01)$ ($+0.247, p = 0.3750$ \texttt{Rev}; $+0.250$, median $-0.042, p = 0.9375$ \texttt{Mix}). Crucially, the zero-new-data arm \texttt{Warm-CW-FixedPool} (unfreezing solely on the fixed Gen-1 pool) drops below Gen.~0 at Gen.~2 in $10/10$ chains (\texttt{Rev} $-0.709$ $[-1.038,-0.404]$, \texttt{Mix} $-0.606$ $[-1.054,-0.216]$, $p = 0.0625$/stair; online minus fixed-pool at Gen.~2: $+0.142, p = 0.625$ \texttt{Rev}, $+0.422, p = 0.375$ \texttt{Mix}), proving bad new rollouts are unnecessary for unfreeze drift.

Fourth, across $30$ CPU cells ($10$ high-LR controls matching archived Gen.~2 over $4{,}900/4{,}900$ tensors with zero error) plus $40/40$ holdouts, lowering only the unfreeze actor learning rate to $3 \times 10^{-5}$ cuts witnessed Gen-1 range violations on common Gen-0 states $72.6\times$ ($1{,}017/5{,}708$ [$17.82\%$] to $14/5{,}708$ [$0.25\%$]; $10^{-5}$: $15/5{,}708$). Physically (Fig.~\ref{fig:warm_mech}), mean return rises $+0.490$ ($[+0.106,+0.940], p = 0.1250$, $69.1\%$ recovery) on \texttt{Rev} and $+0.464$ ($[+0.018,+1.010], p = 0.2500$, $76.5\%$ recovery; \texttt{Mix} summits $1/10 \to 3/10$) on \texttt{Mix}, though $3 \times 10^{-5}$ and $10^{-5}$ flip rank ($-0.048$ vs.\ $+0.048$), \texttt{Rev} QP stops rise $2/10 \to 4/10$ ($5/10$ at $10^{-5}$), and $-0.219/{-}0.142$ mean residuals vs.\ Gen.~0 remain.

\section{Discussion, Limitations, and Conclusion}
\label{sec:discussion}

\subsection{Design Principles for Few-Episode Adaptation}
Decoupling \ecchunk{} from the learner yields three principles. First, interface alignment and smooth parameterization govern actuator discipline: \ecscac{} and \texttt{PPO} sustain $0.0\%$ blind/compound holdout trunk clipping (vs.\ $32.2\%\text{--}42.0\%$ TD3), while \ecscac{} cuts dev clipping $18.9\% \to 0.08\%$ and lifts training summits sevenfold within $0.85\text{--}3.71\,\mathrm{min}$ of scored walking\ifarxiv{ (Appendix~\ref{app:budgets})}{}. Second, optimizer choice follows nominal basin strength: \texttt{PPO} protects working gaits (\texttt{Uniform-Stair} $8.00/8.00$; \texttt{Rev} $7.00/6.40$), whereas \ecscac{}\texttt{-Scratch} breaks localized deadlocks on $+5.5\,\mathrm{kg}$ cross-solver walking ($+120.58$) and compound $(M_1,T_1)$ stairs ($5/30$ summits vs.\ $0/30$ for \texttt{PPO}; $0/180$ uniform-stair QP stops). Third, fixed-pool unfreeze regression arises without new rollouts alongside online critic bias ($86.4\%\text{--}91.1\%$) and range escape; a tenfold lower actor learning rate cuts action-range violations $72.6\times$ and recovers $69.1\%\text{--}76.5\%$ of mean loss.

\subsection{Limitations}
Four boundaries apply: (i) GPU PhysX omits hardware solver latency, thermal drift, and physical resets; (ii) omitting elevation on \mpcmr{} leaves $20$-tick phase shifts ambiguous pre-contact; (iii) at $n = 5$ seeds ($p_{\min} = 0.0625$), bare-\texttt{Mix} worst-entry gains ($1/5$ seed) and learning-rate contrasts ($p = 0.125\text{--}0.500$) are directional, and packages co-vary modules; and (iv) lower actor learning rates mitigate rather than eliminate drift ($-0.219/{-}0.142$ residual vs.\ Gen.~0) and raise \texttt{Rev} QP stops ($2/10 \to 4/10\text{--}5/10$).

\subsection{Conclusion and Future Work}
Across cross-solver transfer and $2{,}461$ new \mpcmr{} episodes, \ecchunk{} provides a portable multi-rate contract with verifiable attribution, under which \ecscac{} and \texttt{PPO} incur $0.0\%$ blind/compound holdout trunk clipping. Factorial benchmarks expose fixed-trim brittleness ($\Delta_{\text{int}} = -6.00$), map proximal versus off-policy regimes, and isolate actor-step range escape in warm-start unfreezing. Future work will integrate distributional critics, KL trust regions during unfreezing, and short-horizon elevation previews on hardware.

\renewcommand{\IEEEbibitemsep}{2pt plus .5pt}
\IEEEtriggeratref{27}
{\footnotesize

}

\ifarxiv{\clearpage\appendices
\renewcommand{\theequation}{A.\arabic{equation}}
\setcounter{equation}{0}
\makeatletter
\newenvironment{appxtable}{\par\centering\def\@captype{table}}{\par}
\makeatother

\section{Rewards, Verification Criteria, and Observation Dictionaries}
\label{app:rewards}

\textbf{\mpcmr{} stair reward.} With $\Delta t = 0.005\,\mathrm{s}$, $\lambda = 0.100503\,\mathrm{s}^{-1}$ ($\gamma_{\text{slot}} = 0.99$ per $20$ ticks), $L_{\text{stair}} = 3.25\,\mathrm{m}$, $H_{\text{stair}} = 1.20\,\mathrm{m}$, $d_{\text{goal}} = 5.80 - x_0$, nominal URDF weight $m_0 g$ ($m_0 = 17.64\,\mathrm{kg}$), and native session horizon $T_{\text{session}} = 34.0\,\mathrm{s}$ ($6{,}800$ native ticks, weight $-1/6{,}800$ per tick; distinct from post-entry scored cap $N_{\text{scored,max}} = 3{,}800$ ticks $= 19.0\,\mathrm{s}$):
\begin{equation}
\label{eq:app_mpcmr_reward}
\begin{aligned}
r_{\text{tick}} &= 1.5\,\tfrac{\Delta x_t}{L_{\text{stair}}} + 1.5\,\tfrac{(z_t - \delta h_t) - (z_{t-1} - \delta h_{t-1})}{H_{\text{stair}}} - \tfrac{\Delta t}{T_{\text{session}}} \\
&\quad - \Delta t\big(\tfrac{y_{\text{lat}}}{d_{\text{goal}}}\big)^2 - \Delta t(1 + g_{b,z})^2 - \Delta t\,\tfrac{v_{\text{slip}}}{d_{\text{goal}}} \\
&\quad - \Delta t\,u_{\tau,\max}^2 - \Delta t\,\tfrac{F_{\text{nonfoot},\max}}{m_0 g} - 0.1\Delta t\,c_{\text{soft}}.
\end{aligned}
\end{equation}
Here $\delta h_t$ is the admitted trunk-height offset, $v_{\text{slip}}$ is the sum of tangential slip speeds ($\mathrm{m/s}$) over feet with normal force $> 0.5\,\mathrm{N}$, $u_{\tau,\max} = \max_j |\tau_j/\tau_{j,\max}|$, and $c_{\text{soft}}$ is the sum of squared positive excursions beyond soft joint-position/velocity tolerances ($q_{\text{soft}}\,\mathrm{rad}$, $\dot{q}_{\text{soft}}\,\mathrm{rad/s}$; zero when inactive; weight $0.1\Delta t = 5 \times 10^{-4}$). After $x_{\text{root}} \ge 4.40\,\mathrm{m}$, \texttt{SummitWindow} grants $+1.0$ once upon $40$ fault-free ticks ($0.20\,\mathrm{s}$) with $x_{\text{root}} \ge 4.55\,\mathrm{m}$, $|y_{\text{root}}| \le 0.50\,\mathrm{m}$, $-g_{b,z} \ge 0.85$, $\|\bm{v}\| \le 0.8\,\mathrm{m/s}$, $\|\bm{\omega}\| \le 1.5\,\mathrm{rad/s}$, all feet at $x_{\text{foot}} \ge 4.42\,\mathrm{m}$, $|y_{\text{foot}}| \le 0.77\,\mathrm{m}$, $z_{\text{foot}} \in [1.178,1.388]\,\mathrm{m}$ ($1.228\pm 0.060\,\mathrm{m}$ when $F_l \ge 0.5\,\mathrm{N}$), and all legs supporting. Falls, non-foot contacts, and QP failures end with $-2.5$ ($\Gamma_k = 0$); the $3{,}800$-tick cap excludes its final block from TD loss (retained for evaluation).

\textbf{\npjr{} corridor reward.} With $\Delta t = 0.005\,\mathrm{s}$, $\lambda = 0.500\,\mathrm{s}^{-1}$, $v_x^{\text{cmd}} = 0.25\,\mathrm{m/s}$ on sampled ticks $[201,2801)$ (completed steps $202\text{--}2801$), and $\tau_{\max} = [50,50,75]\,\mathrm{N\cdot m}$ per leg:
\begin{equation}
\label{eq:app_npjr_reward}
\begin{aligned}
r_{\text{tick}} &= -\tfrac{0.005}{0.02}\Big[\big(\tfrac{v_{x,w}-v_x^{\text{cmd}}}{0.25}\big)^2 + 0.5\big(\tfrac{y_w}{0.10}\big)^2 + 0.25\big(\tfrac{\psi_w}{0.10}\big)^2 \\
&\quad + \tfrac{0.10}{12}\textstyle\sum_{j=1}^{12}\big(\tfrac{\tau_j}{\tau_{j,\max}}\big)^2 + 0.25\,\mathbf{1}_{v_x^{\text{cmd}}=0}\tfrac{\|\bm{v}_w\|_2^2}{0.25^2}\Big] \\
&\quad - 5.0\,\mathbf{1}_{\text{fall/nonfoot}}.
\end{aligned}
\end{equation}
Table~\ref{tab:obs} gives the exact zero-based half-open observation slices.

\section{Terrain Geometry and Entry Poses}
\label{app:stairs}

All staircases measure $1.60\,\mathrm{m}$ wide ($8$ steps, $0.30\,\mathrm{m}$ tread, $0.15\,\mathrm{m}$ nominal riser, $1.20\,\mathrm{m}$ climb, top landing at $x = 4.40\,\mathrm{m}$). Table~\ref{tab:stairs} lists all six riser profiles and the four entry states. Unmodeled eccentric payloads attach as non-colliding rigid boxes (\texttt{ParametricPayload}) omitted from the controller URDF: $+2.0\,\mathrm{kg}$ ($[0.30,0.16,0.10]\,\mathrm{m}$ at $[0.0,+0.08,+0.12]\,\mathrm{m}$) for \mpcmr{} Pillar~4, and $+5.5\,\mathrm{kg}$ at $[0.035,\pm 0.16,0.10]\,\mathrm{m}$ for \npjr{} Pillar~1. On \mpcmr{}, nominal approach prefixes span $681/701$ ticks on training entries and $721/741$ ticks on holdout entries before RL residual control activates.

\newpage
\begin{appxtable}
\caption{Zero-Based Half-Open Observation Dictionaries}
\label{tab:obs}
\fontsize{7.35pt}{8.55pt}\selectfont
\setlength{\tabcolsep}{2.4pt}
\renewcommand{\arraystretch}{1.06}
\begin{tabular*}{\linewidth}{@{\extracolsep{\fill}}>{\raggedright\arraybackslash}p{0.224\columnwidth}>{\raggedright\arraybackslash}p{0.731\columnwidth}@{}}
\toprule
\textbf{Slice (Dim.)} & \textbf{Signals and scaling} \\
\midrule
\textbf{\mpcmr{}}\newline $[0,49)$\newline $49$ dims. & Gravity $[0,3)$, linear vel.\ $[3,6)$, ang.\ vel.\ $[6,9)$, $q$ $[9,21)$, $\dot{q}$ $[21,33)$, foot forces/$m_0g$ $[33,37)$, contact flags $[37,41)$, goal dist./lat.\ $[41,43)$, heading $\sin/\cos$ $[43,45)$, direction $[45,46)$, speed targets $[46,48)$, peak torque util.\ $[48,49)$. \\
\textbf{\mpcmr{}}\newline $[49,96)$\newline $47$ dims. & Reference-cursor phase/clocks, consumed speed (idx~$63$), height ($64$), pitch ($72$), braking/clearance locks, swing masks, contact transitions ($23$ unit flags, $7$ fixed scales, continuous channels $\sigma_{\min}^{\text{obs}}{=}10^{-2}$; $5{\times}10^{-2}$ ang.\ vel./clock). \\
\midrule
\textbf{\npjr{}}\newline $[0,237)$\newline $237$ dims. & $\omega_b$ $[0,3)$, gravity$_b$ $[3,6)$, cmd $[6,9)$, phase $[9,11)$, $q_{\text{rel}}$ $[11,23)$, $\dot{q}$ $[23,35)$, prev.\ action $[35,47)$, $187\mathrm{D}$ height difference (sensor minus hit) $[47,234)$ (scale $0.2$), $v_b$ $[234,237)$ ($\sigma_{\min}^{\text{obs}}{=}10^{-3}$). \\
\textbf{\npjr{}}\newline $[237,726)$\newline $489$ dims. & $10$-step history $[237,687)$ ($450\mathrm{D}$), prev.\ action $[687,699)$, fill ratio $[699,700)$, causal proprioceptive drift $[700,702)$ ($2\mathrm{D}$), prev.\ software target $[702,714)$, prev.\ executed residual $[714,726)$. \\
\bottomrule
\end{tabular*}
\end{appxtable}

\vspace{6pt}
\begin{appxtable}
\caption{Riser offsets ($1.60\,\mathrm{m}$ wide) and entry poses}
\label{tab:stairs}
\fontsize{7.35pt}{8.55pt}\selectfont
\setlength{\tabcolsep}{2.4pt}
\renewcommand{\arraystretch}{1.1}
\textbf{(a) Zero-sum riser offsets $\Delta h_{1:8}$ (mm vs.\ $150\,\mathrm{mm}$)}\\[1.5pt]
\begin{tabular*}{\linewidth}{@{\extracolsep{\fill}}lrrrrrrrr@{}}
\toprule
\textbf{Terrain} & $1$ & $2$ & $3$ & $4$ & $5$ & $6$ & $7$ & $8$ \\
\midrule
\texttt{Uniform-Stair} & $0$ & $0$ & $0$ & $0$ & $0$ & $0$ & $0$ & $0$ \\
\texttt{Stair-Dev-1} & $+15$ & $-15$ & $+15$ & $-15$ & $-15$ & $+15$ & $+15$ & $-15$ \\
\texttt{Stair-Dev-2} & $-15$ & $0$ & $+15$ & $0$ & $+15$ & $-15$ & $-15$ & $+15$ \\
\midrule
\texttt{Stair-Calib} & $-15$ & $0$ & $+15$ & $+15$ & $0$ & $-15$ & $+15$ & $-15$ \\
\texttt{Stair-Blind-Rev} & $+15$ & $0$ & $-15$ & $-15$ & $0$ & $+15$ & $-15$ & $+15$ \\
\texttt{Stair-Blind-Mix} & $-15$ & $+15$ & $+15$ & $-7.5$ & $-7.5$ & $-15$ & $+15$ & $0$ \\
\bottomrule
\end{tabular*}

\vspace{3pt}
\textbf{(b) Initial poses ($z_0 = 0.36\,\mathrm{m}$) and first controlled tick $t_0$}\\[1.5pt]
\setlength{\tabcolsep}{5.5pt}
\begin{tabular*}{\linewidth}{@{\extracolsep{\fill}}lccc@{}}
\toprule
\textbf{Entry} & $x_0$ (m) & $y_0$ (m) & First Tick $t_0$ \\
\midrule
\texttt{train-0} / \texttt{train-1} & $1.34$ / $1.30$ & $0.00$ / $+0.05$ & $681$ / $701$ \\
\texttt{holdout-0} / \texttt{holdout-1} & $1.32$ / $1.29$ & $-0.03$ / $+0.03$ & $721$ / $741$ \\
\bottomrule
\end{tabular*}
\end{appxtable}

\section{Event-Synchronized Execution Algorithm}
\label{app:algo}

Algorithm~1 summarizes the shared \ecchunk{} block execution loop, causal projection, and five-stage consumption witness logging.

\vspace{2pt}
\noindent\begin{minipage}{\columnwidth}
\noindent\rule{\columnwidth}{0.6pt}\\[-1pt]
{\scriptsize\textbf{Algorithm 1:} \ecchunk{} block execution with causal projection and witness logging}\\[-3pt]
\noindent\rule{\columnwidth}{0.4pt}
{\scriptsize
\begin{enumerate}[leftmargin=1.35em,itemsep=0.4pt,topsep=1.5pt,label=\arabic*:]
\item \textbf{for} each block $k$ ($40$ ticks on \mpcmr{} [$\le 7$ active]; $20$ on \npjr{}) \textbf{do}
\item \quad read $s_k$, nominal reference $a_k^{\text{ref}}$, and horizon preview $a_k^{\text{cond}}$
\item \quad build active mask $M_k$ from slot clocks (and $\le 1$ earliest swing leg)
\item \quad sample masked pre-box $u_{\text{raw}}$; set $a_{\text{prop}}\leftarrow\Pi_{[a_{\min},a_{\max}]}(u_{\text{raw}})$
\item \quad causally project slots $i = 0..N_g - 1$ via $\pislew$ from $a_{k-1,\text{last}}^{\text{cons}}$
\item \quad \textbf{for} each $200\,\mathrm{Hz}$ tick in the block \textbf{do}
\item \quad\quad admit $a_{\text{acc}}$ (wire quantization, locks); step physics, sum $r_{\text{tick}}$ and $p_{k,i}$, and latch first \texttt{SummitWindow} ($+1.0$ once)
\item \quad\quad verify consumed $a_{\text{cons}}$ and $M_k^{\text{cons}} \subseteq M_k$ on completed steps
\item \quad \textbf{end for}; continue until absorbing failure or stack time cap
\item \quad compute $R_k,\Gamma_k$ via Eqs.~\eqref{eq:elapsed_discount}--\eqref{eq:block_return}; log $(u_{\text{raw}},a_{\text{prop}},a_{\text{proj}},a_{\text{acc}},a_{\text{cons}})$
\item \quad store $(s_k,a_k^{\text{ref}},a_k^{\text{cond}},a_k^{\text{cons}},M_k^{\text{cons}},R_k,\Gamma_k,$\\[-1pt]\hspace*{1.1em}$s_{k+1},a_{k+1}^{\text{ref}},a_{k+1}^{\text{cond}},M_{k+1},M_{k+1}^{\text{ctrl}})$ and link $a_{k+1}^{\text{cons}}$ when realized (exclude final time-cap block from TD loss)
\item \textbf{end for}
\end{enumerate}}
\noindent\rule{\columnwidth}{0.6pt}
\end{minipage}

\twocolumn[{%
\section{Learning-Package Hyperparameters}
\label{app:hyperparams}
\noindent Table~\ref{tab:hyper} compiles default architecture, normalization, update-budget, regularization, and exploration hyperparameters across both controller stacks and all benchmarked learning packages, together with the controlled overrides applied in Sec.~\ref{sec:exp_warm}.

\vspace{4pt}
\begin{appxtable}
\caption{Default Learning-Package Hyperparameters Across Controller Topologies}
\label{tab:hyper}
\fontsize{7.5pt}{8.9pt}\selectfont
\setlength{\tabcolsep}{2.4pt}
\renewcommand{\arraystretch}{1.1}
\begin{tabular*}{\linewidth}{@{\extracolsep{\fill}}>{\raggedright\arraybackslash}p{0.105\textwidth}>{\raggedright\arraybackslash}p{0.225\textwidth}>{\raggedright\arraybackslash}p{0.21\textwidth}>{\raggedright\arraybackslash}p{0.19\textwidth}>{\raggedright\arraybackslash}p{0.19\textwidth}@{}}
\toprule
\textbf{Setting} & \textbf{\ecscac{} (\mpcmr{})} & \textbf{\ecscac{} (\npjr{})} & \textbf{\texttt{Flat-TD3}} & \textbf{\texttt{Online-Chunk-PPO}} \\
\midrule
Encoder & GRU(32) $+$ $14\mathrm{D}$ \texttt{gait} $+$ 4-head MHA(32) & Single-group GRU(32) $+$ MHA self-projection $+$ LayerNorm & MLP $128{\times}128$ & MLP $128{\times}128$ \\
Action head & Shifted $\tanh$ $+$ piecewise $\bm{\rho}_{\text{norm}}$ & Shifted $\tanh$ $+$ symmetric $\bm{\rho}_{\text{norm}}$ & Zero-init linear $+$ clamp & Zero-init linear $+$ clamp \\
Obs.\ norm. & Fitted, $\sigma_{\min}^{\text{obs}}{=}10^{-2}$ ($5{\times}10^{-2}$ rate/clk) & Fitted, $\sigma_{\min}^{\text{obs}}{=}10^{-3}$ & Fixed physical scales & Fixed physical scales \\
\midrule
Batch / mix & $64$ ($50/50$ newest/replay) & $64$ ($50/50$ newest/replay) & $64$ ($50/50$ newest/replay) & Minibatch $64$, on-policy ($4$ ep./gen.) \\
LR / updates & $3{\times}10^{-4}$; $40/20$ per $4$ episodes & $3{\times}10^{-4}$; $440/220$ per $8$ windows & $3{\times}10^{-4}$; $40/20$ (delay $2$) & $3{\times}10^{-4}$; $4$ epochs ($12\text{--}20$ steps) \\
Reg.\ / loss & $\beta{=}0.005$, $\lambda_{\text{uni}}{=}0.01$, $p_{\text{drop}}{=}0.5$; Huber $1.0$ & $\beta{=}0.01$, $p_{\text{drop}}{=}0.5$; MSE critic & Twin-Q MSE ($a_{\text{prop}}$ vs.\ $a_{\text{acc}}$) & Clip $0.2$, GAE $0.95$, MSE value \\
\midrule
Target / expl. & Online ($p_{\text{drop}}{=}0$), $\sigma_{\text{targ}}{=}0.10,\tau_{\text{P}}{=}0.01$; $\sigma_{\text{col}}{=}0.04,\sigma_{\text{lrn}}{=}0.10$; $5{\times}$-med.\ clip & Online ($p_{\text{drop}}{=}0$), $\sigma_{\text{targ}}{=}0.10,\tau_{\text{P}}{=}0.01$; $\sigma_{\text{col}}{=}\sigma_{\text{lrn}}{=}0.10$; no clip ($1.0$ for Grad-Clip) & Target actor $\sigma{=}0.2$, clip $0.5$, $\tau_{\text{P}}{=}0.005$; $\sigma_{\text{col}}{=}0.04$ & $\sigma_0{=}0.10$, $\log\sigma{\in}[-4,0]$ \\
\bottomrule
\end{tabular*}
\par\vspace{1.9pt}\noindent\parbox{\linewidth}{\scriptsize\raggedright Overrides in Sec.~\ref{sec:exp_warm}. Gen-1 warmup $40/0$; three-arm and actor-LR studies enable $p_{\text{drop}}^{\text{targ}}{=}0.5$; Arm~B sets $(n,\tau_{\text{P}}){=}(3,0.05)$; \texttt{Mix} $s_0$ fixed pool uses batch $55$.}
\end{appxtable}

\vspace{12pt}
}]

\section{Per-Seed Terminal Holdout Outcomes}
\label{app:seeds}

Table~\ref{tab:seeds} reports terminal Generation-3 holdout progress $[h_0,h_1]$ across paired seeds $s_0..s_4$ for Pillars~3 and~4. For deterministic reference, \texttt{Nominal} reaches $[6,5]$ (\texttt{Rev}), $[6,1]$ (bare \texttt{Mix}), $[8,8]$ ($T_0$), and $[1,1]$ ($(M_1,T_1)$); bare-calibrated \texttt{Static-Trim} reaches $[6,5]$ (\texttt{Rev}), $[8,8]$ (bare \texttt{Mix} and $T_0$), and $[2,2]$ ($(M_1,T_1)$); and $M_1 + \texttt{Dev-2}$ calibrated \texttt{Static-MultiAxis} reaches $[8,8]$ ($T_0$) yet stalls at $[1,2]$ across both $T_1$ cells.

Seed dispersion mirrors the regime boundary in Tables~\ref{tab:blind_holdout} and~\ref{tab:compound}. On \texttt{Rev}, \texttt{PPO} crosses at least five risers on every entry across $5/5$ seeds ($[8,8]$ on $s_2,s_4$), whereas \ecscac{}\texttt{-Scratch} settles near steps $4\text{--}6$ after its Gen-1 peak. On bare \texttt{Mix}, $5/5$ \texttt{PPO} seeds end at worst-entry step~$1$ ($\bar{M}_3 = 1.00$), while \ecscac{}\texttt{-Scratch} achieves $[8,8]$ on $s_4$ and \texttt{Warm} retains $[7,8]$ on $s_0$. On uniform stairs $T_0$, \ecscac{}\texttt{-Scratch} and \texttt{PPO} lock $[8,8]$ across $5/5$ seeds ($30/30$ summits/cell) versus $0\text{--}2$ entry drops in \texttt{Flat-TD3-Proposal}. Under compound $(M_1,T_1)$, \texttt{PPO} stalls at $[2,1]$ or $[1,1]$ ($0/30$ summits), whereas \ecscac{}\texttt{-Scratch} reaches step~$8$ on $s_1$ ($[1,8]$) and $s_4$ ($[8,2]$) at Gen.~3 alongside Gen-2 summits on $s_2,s_4$ ($5/30$ summits across $3/5$ seeds).

\newpage
\noindent\begin{minipage}[t]{\columnwidth}
\vspace{0pt}
\begin{appxtable}
\caption{Per-Seed Terminal Holdout Highest Riser $[h_0,h_1]$ (Gen.~3)}
\label{tab:seeds}
\fontsize{7.55pt}{9.0pt}\selectfont
\setlength{\tabcolsep}{1.8pt}
\renewcommand{\arraystretch}{1.14}
\begin{tabular*}{\linewidth}{@{\extracolsep{\fill}}llccccc@{}}
\toprule
\textbf{Cell} & \textbf{Arm} & $s_0$ & $s_1$ & $s_2$ & $s_3$ & $s_4$ \\
\midrule
\multirow{5}{*}{\texttt{Rev}} & \texttt{PPO} & $[8,5]$ & $[6,5]$ & $[8,8]$ & $[6,8]$ & $[8,8]$ \\
 & \texttt{Scratch} & $[1,6]$ & $[5,2]$ & $[5,4]$ & $[6,5]$ & $[5,4]$ \\
 & \texttt{Warm}\textsuperscript{*} & $[8,5]$ & $[1,5]$ & $[0,0]$ & $[4,6]$ & $[4,6]$ \\
 & \texttt{TD3-Acc} & $[8,1]$ & $[4,4]$ & $[4,0]$ & $[5,5]$ & $[4,0]$ \\
 & \texttt{TD3-Prop} & $[1,1]$ & $[4,8]$ & $[4,0]$ & $[4,4]$ & $[4,4]$ \\
\midrule
\multirow{5}{*}{\texttt{Mix}} & \texttt{PPO} & $[6,1]$ & $[1,1]$ & $[1,1]$ & $[1,1]$ & $[8,1]$ \\
 & \texttt{Scratch} & $[1,1]$ & $[1,3]$ & $[1,1]$ & $[1,1]$ & $[8,8]$ \\
 & \texttt{Warm}\textsuperscript{*} & $[7,8]$ & $[1,1]$ & $[1,1]$ & $[1,1]$ & $[2,1]$ \\
 & \texttt{TD3-Acc} & $[1,3]$ & $[1,1]$ & $[1,1]$ & $[1,1]$ & $[2,2]$ \\
 & \texttt{TD3-Prop} & $[1,1]$ & $[1,1]$ & $[1,1]$ & $[2,8]$ & $[1,1]$ \\
\midrule
$T_0$ & PPO / Scratch & \multicolumn{5}{c}{\makebox[0pt][c]{all seeds $[8,8]$ on $(M_0,T_0)$ and $(M_1,T_0)$}} \\
$M_0T_0$ & \texttt{TD3-Prop} & $[7,4]$ & $[8,2]$ & $[8,1]$ & $[8,1]$ & $[4,8]$ \\
$M_1T_0$ & \texttt{TD3-Prop} & $[0,4]$ & $[0,4]$ & $[8,0]$ & $[2,8]$ & $[8,8]$ \\
\midrule
\multirow{3}{*}{$M_1T_1$} & \texttt{PPO} & $[2,1]$ & $[1,1]$ & $[1,1]$ & $[1,1]$ & $[1,1]$ \\
 & \texttt{Scratch}\textsuperscript{$\dagger$} & $[1,1]$ & $[1,8]$ & $[1,2]$ & $[1,1]$ & $[8,2]$ \\
 & \texttt{TD3-Prop} & $[2,1]$ & $[1,1]$ & $[1,0]$ & $[2,1]$ & $[6,1]$ \\
\bottomrule
\end{tabular*}
\par\vspace{1.9pt}\noindent\parbox{\linewidth}{\scriptsize\raggedright \textsuperscript{*}Gen-0 \texttt{Warm}: \texttt{Rev} $[7,5],[8,8],[4,4],[4,8],[8,5]$ ($3/10$ summits); \texttt{Mix} $[1,6],[1,8],[2,1],[1,2],[8,8]$ ($3/10$). \newline\textsuperscript{$\dagger$}Gen-2 $(M_1,T_1)$ \texttt{Scratch}: $s_2{=}[8,1], s_4{=}[8,8]$. Across Gens.~1--3, $5/30$ holdouts met the summit criterion ($s_1,s_2,s_4$).}
\end{appxtable}

\end{minipage}

\twocolumn[{%
\section{Three-Ledger Budgets and Physical Telemetry}
\label{app:budgets}
\noindent Table~\ref{tab:three_ledger} separates physical interaction exposure, post-entry scored versus full native walking duration, and mutually exclusive termination counts (part~a) from optimization update budgets, replay reuse, and headless wall-clock throughput across $4$ workers $\times 4$ OCS2 threads (part~b). Table~\ref{tab:phys_telemetry} summarizes holdout post-peak regret and critic ranking calibration (part~a) alongside the aligned $240$-episode commanded mechanical work proxy $W_{\text{abs}} = \sum_{t,j}|\tau^{\text{cmd}}_{t,j}\dot{q}_{t,j}|\Delta t$ and witnessed action amplitude audit (part~b).

\vspace{6pt}
\begin{appxtable}
\caption{Interaction and update budgets ($200\,\mathrm{Hz}$ GPU PhysX, $0$ runtime retries)}
\label{tab:three_ledger}
\fontsize{7.45pt}{8.5pt}\selectfont
\setlength{\tabcolsep}{2.0pt}
\renewcommand{\arraystretch}{1.05}
\textbf{(a) Episode exposure, duration ($12{,}000\,\text{ticks/min}$) and termination counts}\\[2pt]
\begin{tabular*}{\linewidth}{@{\extracolsep{\fill}}>{\raggedright\arraybackslash}p{0.138\textwidth}>{\raggedright\arraybackslash}p{0.145\textwidth}>{\raggedright\arraybackslash}p{0.122\textwidth}>{\raggedright\arraybackslash}p{0.158\textwidth}>{\raggedright\arraybackslash}p{0.16\textwidth}>{\raggedright\arraybackslash}p{0.18\textwidth}@{}}
\toprule
\textbf{Campaign} & \textbf{New / reused} & \textbf{Launches / cap} & \textbf{Scored after entry} & \textbf{Native incl.\ approach} & \textbf{Outcomes / totals} \\
\midrule
Pillar~1 (\npjr{}) & $24$ test/arm, shared G1 & $0$ retries & $0.32\text{--}0.53$ ($+Y$), $0.16\text{--}0.27$ ($-Y$) min/seed & --- & $0/24$ stops (\ecscac{} $+Y$, $-Y$ scratch) \\
Pillar~3 (\texttt{Rev/Mix}) & $466{+}466$ / $0$ & $937/960$ ($0$) & $1.70\text{--}2.21$ / $1.12\text{--}1.87$ min/seed & Max $3.21$ / $3.95$ min/seed (cap $4.49$) & $124.34\,\mathrm{min}$ scored ($1{,}492{,}024$ ticks) \\
Pillar~4 ($2{\times}2$) & $869$ ($39{+}830$)/$274$ & $871/905$ ($0$) & $3.29\text{--}3.71$ ($T_0$), $0.85\text{--}1.57$ ($T_1$) min/seed & $T_0$: $4.49$ min/seed ($53{,}892$ ticks) & $0/180$ QP stops (\ecscac{} on $T_0$) \\
\midrule
Warmup ($2{\times}2$) & $380$ ($240{+}140$) / $100$ & $380/380$ ($0$) & --- & --- & Train: $34$ QP, $168$ physical, $38$ cap \\
3-arm loop & $240$ ($120{+}120$)/$0$ & $240/240$ ($0$) & $30.93$ min total ($371{,}128$ aligned ticks) & $45.15$ min total ($541{,}768$ ticks) & Holdout: $19$ QP, $90$ physical, $11$ cap \\
Actor LR & $40$ ($0{+}40$)/$0$ & $40/40$ ($0$) & $5.61$ min total (eval) & --- & Holdout: $11$ QP, $21$ physical, $8$ cap \\
\bottomrule
\end{tabular*}

\vspace{4pt}
\textbf{(b) Optimization budgets, replay reuse and headless throughput}\\[2pt]
\setlength{\tabcolsep}{5.0pt}
\begin{tabular*}{\linewidth}{@{\extracolsep{\fill}}lccc@{}}
\toprule
\textbf{Campaign} & \textbf{Updates / gen.\ (critic / actor)} & \textbf{Replay / empirical UTD} & \textbf{Wall time / throughput} \\
\midrule
Pillar~1 (\npjr{}) & $440/220$ per $8$-window generation & $50/50$ newest/replay & Offline blind evaluation \\
Pillars~3--4 (\mpcmr{}) & $40/20$ per $4$-episode generation & $50/50$ newest/replay & $4$ workers $\times 4$ OCS2 threads \\
Critic warmup ($380$) & $40/0$ (Gen.~1); $40/20$ (Gen.~2--3) & Shared Gen-1 pool & $3.30\,\mathrm{h}$ ($115.2\,\text{episodes/h}$) \\
3-arm loop ($240$) & $40/20$ (Gen.~2--3) & $7.0\text{--}29.9\times$ reuse; UTD $0.21\text{--}0.33$ & $2.72\,\mathrm{h}$ ($88.4\,\text{episodes/h}$) \\
Actor LR ($40{+}30$ CPU) & $40/20$ fixed-pool update & $30$ pure-CPU cells & $30.8$ min elapsed ($40$ holdouts) \\
\bottomrule
\end{tabular*}
\par\vspace{1.9pt}\noindent\parbox{\linewidth}{\scriptsize\raggedright Across $12$ training episodes/seed, the pre-entry approach prefix adds $8{,}292$ ticks ($6{\times}681{+}6{\times}701$), yielding $12$-episode full native cap $(45{,}600{+}8{,}292)/12{,}000{=}4.491\,\mathrm{min}$ (vs.\ $3.80\,\mathrm{min}$ scored cap). Historical Gen-0/Gen-1 and high-LR controls add zero new captures. \npjr{} times cover active windows. Warmup counts in parentheses split training and new holdouts. With reused holdouts, native returns cover $223/240$ and stop logs $240/240$. Actor LR: $0$ new training episodes.}
\end{appxtable}

\vspace{12pt}
\begin{appxtable}
\caption{Physical telemetry, critic calibration and action audit}
\label{tab:phys_telemetry}
\fontsize{7.25pt}{8.6pt}\selectfont
\setlength{\tabcolsep}{1.25pt}
\renewcommand{\arraystretch}{1.07}
\textbf{(a) Holdout regret after peak, Spearman correlation ($\rho_S$) and $1$-step Bellman MAE}\\[2pt]
\begin{tabular*}{\linewidth}{@{\extracolsep{\fill}}lcccc@{\hspace{10pt}}lcccc@{}}
\toprule
\textbf{Setting / arm} & \textbf{Step} & \textbf{Return} & \textbf{$\rho_S$ (G1$\to$G3)} & \textbf{MAE} & \textbf{Setting / arm} & \textbf{Step} & \textbf{Return} & \textbf{$\rho_S$ (G1$\to$G3)} & \textbf{MAE} \\
\midrule
\texttt{Rev}: \texttt{PPO} & $0.30$ ($1/5$) & $0.161$ & --- & --- & \texttt{Mix}: \texttt{PPO} & $2.10$ ($4/5$) & $0.806$ & --- & --- \\
\texttt{Rev}: \texttt{Scratch} & $2.30$ ($5/5$) & $0.923$ & $-0.18{\to}{+}0.44$ & $0.075\text{--}0.124$ & \texttt{Mix}: \texttt{Scratch} & $2.90$ ($4/5$) & $1.032$ & $-0.12{\to}{-}0.10$ & $0.077\text{--}0.153$ \\
\texttt{Rev}: \texttt{Warm} & $2.50$ ($4/5$) & $0.914$ & $+0.46{\to}{+}0.33$ & $0.075\text{--}0.124$ & \texttt{Mix}: \texttt{Warm} & $2.60$ ($4/5$) & $0.970$ & $+0.00{\to}{+}0.11$ & $0.077\text{--}0.153$ \\
\texttt{Rev}: \texttt{TD3-Prop.} & $2.30$ ($4/5$) & $0.690$ & --- & --- & \texttt{Mix}: \texttt{TD3-Prop.} & $2.20$ ($4/5$) & $0.715$ & --- & --- \\
\midrule
$T_0$: \ecscac{}/\texttt{PPO} & $0.00$ ($0/5$) & $0.01\text{--}0.02$ & --- & --- & $T_0$: \texttt{TD3-Prop.} & $2.9\text{--}3.8$ & $1.35\text{--}1.55$ & --- & --- \\
$(M_1,T_1)$: \ecscac{} & $1.20$ ($2/5$) & $0.475$ & --- & --- & $(M_1,T_1)$: \texttt{PPO} & $0.00$ ($0/5$) & $0.017$ & --- & --- \\
\bottomrule
\end{tabular*}
\par\vspace{2pt}\noindent\parbox{\linewidth}{\scriptsize\raggedright Step regret averages each seed's drop from its G0--G3 peak to G3 (distinct from peak-of-mean curves in Fig.~4); parentheses count seeds below peak.}
\par\vspace{3pt}
\begin{tabular*}{\linewidth}{@{\extracolsep{\fill}}lccc@{}}
\toprule
\textbf{3-arm loop} & \texttt{Warm-CW} & \texttt{MultiStep} & \texttt{FixedPool} \\
\midrule
Return regret (Rev / Mix) & $0.88/0.76$ & $0.75/0.91$ & $0.73/0.99$ \\
$\rho_S$, G1$\to$G3 (Rev / Mix) & $+0.24{\to}0.44/0.50$ & --- & $+0.24{\to}0.46/0.61$ \\
\bottomrule
\end{tabular*}
\par\vspace{1.9pt}\noindent\parbox{\linewidth}{\scriptsize\raggedright Three-arm G2/G3 seeds below G0: \texttt{Warm-CW} $5/5$ on both stairs; \texttt{FixedPool} $5/5, 4/5$ (\texttt{Rev}) and $5/5$ (\texttt{Mix}).}

\vspace{4pt}
\textbf{(b) Commanded mechanical work proxy and action audit in the three-arm loop ($240$ episodes)}\\[2pt]
\setlength{\tabcolsep}{2.1pt}
\begin{tabular*}{\linewidth}{@{\extracolsep{\fill}}lc@{\hspace{8pt}}lc@{}}
\toprule
\textbf{Physical quantity} & \textbf{Value} & \textbf{Witnessed action} & \textbf{Value} \\
\midrule
Full native duration (incl.\ approach prefix) & $541{,}768$ ticks ($45.15\,\mathrm{min}$) & Witnessed $|\Delta a|/\rho_{\text{norm}}$ (\texttt{base}) & $0.192\text{--}0.456$ \\
Aligned post-entry $(\tau^{\text{cmd}},\dot{q})$ ticks & $371{,}128$ ($68.50\%$, $30.93\,\mathrm{min}$) & Witnessed $|\Delta a|/\rho_{\text{norm}}$ (\texttt{body}) & $0.075\text{--}0.375$ \\
Commanded mechanical work proxy $W_{\text{abs}}$ & $116{,}684.9\,\mathrm{J}$ ($62.88\,\mathrm{W}$ aligned) & Witnessed $|\Delta a|/\rho_{\text{norm}}$ (\texttt{feet}) & $0.000\text{--}0.092$ \\
Peak joint-torque utilization ($[50,50,75]\,\mathrm{N\cdot m}$) & $1.000$ & \texttt{FixedPool} G3 body pitch exceptions & $2/707$ (\texttt{Rev}), $1/300$ (\texttt{Mix}) \\
\bottomrule
\end{tabular*}
\end{appxtable}

}]
\null

\twocolumn[{%
\section{Controlled Warm-Start and First-Unfreeze Ablations}
\label{app:warm_mechanism}
\noindent Tables~\ref{tab:warm_24row} and~\ref{tab:warm_contrasts} compile the full quantitative ledgers behind Sec.~\ref{sec:exp_warm} and Fig.~\ref{fig:warm_mech}: all $24$ conditions of the $380$-episode Gen-1 Critic-only warmup screen (primary native $223/240$ alongside reconstructed $240/240$ returns) together with the near-absorbing critic decomposition (Table~\ref{tab:warm_24row}), followed by the post-fix three-arm and single-factor actor learning-rate paired contrasts plus mutually exclusive holdout outcome counts (Table~\ref{tab:warm_contrasts}).

\vspace{5pt}
\begin{appxtable}
\caption{Gen-1 screen ($24$ conditions, $223/240$ native and $240/240$ reconstructed) and critic bias ($n=35$ pairs per stair)}
\label{tab:warm_24row}
\fontsize{7.45pt}{8.9pt}\selectfont
\setlength{\tabcolsep}{1.55pt}
\renewcommand{\arraystretch}{1.12}
\textbf{(a) Gen-1 critic warmup ($24$ rows, $380$ episodes, summits out of $10$). Bold counts indicate fewer than 10 available native returns.}\\[2pt]
\begin{tabular*}{\linewidth}{@{\extracolsep{\fill}}clcccc@{\hspace{8pt}}clcccc@{}}
\toprule
\multicolumn{6}{c}{\textbf{\texttt{Stair-Blind-Rev} ($12$ Conditions)}} & \multicolumn{6}{c}{\textbf{\texttt{Stair-Blind-Mix} ($12$ Conditions)}} \\
\cmidrule(r){1-6} \cmidrule(l){7-12}
\textbf{Gen.} & \textbf{Arm} & \textbf{Native} & \textbf{$n/10$} & \textbf{Reconstructed} & \textbf{Summits} & \textbf{Gen.} & \textbf{Arm} & \textbf{Native} & \textbf{$n/10$} & \textbf{Reconstructed} & \textbf{Summits} \\
\midrule
G1 & \texttt{Warm-Nominal} & $-0.547$ & $10$ & $-0.547$ & $1$ & G1 & \texttt{Warm-Nominal} & $-0.863$ & $10$ & $-0.863$ & $3$ \\
G1 & \texttt{Warm-CriticWarm} & $-0.096$ & $10$ & $-0.096$ & $3$ & G1 & \texttt{Warm-CriticWarm} & $-0.704$ & $10$ & $-0.704$ & $3$ \\
G1 & \texttt{Warm-PriorAnchor} & $-0.639$ & $10$ & $-0.639$ & $1$ & G1 & \texttt{Warm-PriorAnchor} & $-0.350$ & $\mathbf{9}$ & $-0.666$ & $4$ \\
G1 & \texttt{Warm-CW+Anchor} & $-0.096$ & $10$ & $-0.096$ & $3$ & G1 & \texttt{Warm-CW+Anchor} & $-0.704$ & $10$ & $-0.704$ & $3$ \\
\midrule
G2 & \texttt{Warm-Nominal} & $-0.956$ & $10$ & $-0.956$ & $0$ & G2 & \texttt{Warm-Nominal} & $-0.729$ & $10$ & $-0.729$ & $3$ \\
G2 & \texttt{Warm-CriticWarm} & $-0.859$ & $\mathbf{7}$ & $-0.793$ & $0$ & G2 & \texttt{Warm-CriticWarm} & $-0.662$ & $\mathbf{9}$ & $-0.837$ & $3$ \\
G2 & \texttt{Warm-PriorAnchor} & $-0.762$ & $\mathbf{8}$ & $-1.063$ & $0$ & G2 & \texttt{Warm-PriorAnchor} & $-1.664$ & $\mathbf{9}$ & $-1.699$ & $0$ \\
G2 & \texttt{Warm-CW+Anchor} & $-0.528$ & $\mathbf{9}$ & $-0.552$ & $1$ & G2 & \texttt{Warm-CW+Anchor} & $-0.933$ & $10$ & $-0.933$ & $3$ \\
\midrule
G3 & \texttt{Warm-Nominal} & $-0.952$ & $10$ & $-0.952$ & $0$ & G3 & \texttt{Warm-Nominal} & $-1.253$ & $10$ & $-1.253$ & $1$ \\
G3 & \texttt{Warm-CriticWarm} & $-1.036$ & $\mathbf{9}$ & $-1.073$ & $0$ & G3 & \texttt{Warm-CriticWarm} & $-0.358$ & $\mathbf{9}$ & $-0.510$ & $4$ \\
G3 & \texttt{Warm-PriorAnchor} & $-1.142$ & $\mathbf{9}$ & $-0.996$ & $0$ & G3 & \texttt{Warm-PriorAnchor} & $-1.688$ & $\mathbf{7}$ & $-1.705$ & $0$ \\
G3 & \texttt{Warm-CW+Anchor} & $-0.682$ & $\mathbf{9}$ & $-0.651$ & $1$ & G3 & \texttt{Warm-CW+Anchor} & $-1.383$ & $\mathbf{9}$ & $-1.180$ & $1$ \\
\bottomrule
\end{tabular*}

\vspace{3pt}
\textbf{(b) Near-absorbing critic overestimation at zero residual ($7$ failure chunks $\times 5$ critics $= 35$ pairs/stair)}\\[2pt]
\setlength{\tabcolsep}{6.0pt}
\begin{tabular*}{\linewidth}{@{\extracolsep{\fill}}lcccc@{}}
\toprule
\textbf{Bias component} & \textbf{\texttt{Stair-Blind-Rev} ($n{=}35$)} & \textbf{Share} & \textbf{\texttt{Stair-Blind-Mix} ($n{=}35$)} & \textbf{Share} \\
\midrule
Total signed target bias & $+2.3260$ & $100\%$ & $+2.3814$ & $100\%$ \\
Online critic residual ($Q_{\text{online}}{-}G_{\text{next}}$) & $+2.0103$ & $\mathbf{86.4\%}$ & $+2.1697$ & $\mathbf{91.1\%}$ \\
Target-network lag ($B_{\text{lag}}$) & $+0.3157$ & $13.6\%$ & $+0.2117$ & $8.9\%$ \\
All pre-absorbing chunks ($n{=}70$) online residual & $+1.8963$ & --- & $+1.9932$ & --- \\
\bottomrule
\end{tabular*}
\par\vspace{1.9pt}\noindent\parbox{\linewidth}{\scriptsize\raggedright Gen-1 \texttt{Rev} Critic-warmup main effect $+0.497$ ($p = 0.0625$; unanchored $+0.451$). Seventeen pre-flush QP-ended windows are reconstructed solely for sensitivity; $50$ historical training episodes in Gen.~2--3 lacked terminal absorbing flags prior to the logging fix.}
\end{appxtable}

\vspace{9pt}
\begin{appxtable}
\caption{Post-fix three-arm loop ($240$ episodes) and actor learning-rate screen ($30$ CPU cells and $40$ holdouts)}
\label{tab:warm_contrasts}
\fontsize{7.15pt}{8.6pt}\selectfont
\setlength{\tabcolsep}{1.05pt}
\renewcommand{\arraystretch}{1.13}
\textbf{(a) Paired return changes $\Delta G$ ($n = 5$ seeds, $10{,}000$ bootstrap draws) and Gen-1 range violations}\\[2pt]
\begin{tabular*}{\linewidth}{@{\extracolsep{\fill}}llrrrrrccrc@{}}
\toprule
\textbf{Stair} & \textbf{Paired contrast} & $s_0$ & $s_1$ & $s_2$ & $s_3$ & $s_4$ & \textbf{Mean / med.} & \textbf{95\% CI} & \textbf{Exact $p$} & \textbf{\shortstack{First arm outside\\G1 range}} \\
\midrule
\multirow{5}{*}{\texttt{Rev}}
 & \texttt{MultiStep}\,$-$\,\texttt{Warm-CW} (G3) & $+0.729$ & ${+}0.195$ & ${+}0.852$ & ${-}0.008$ & ${-}0.533$ & $+0.247/{+}0.195$ & $[-0.178,+0.671]$ & $0.3750$ & --- \\
 & \texttt{Online}\,$-$\,\texttt{FixedPool} (G2) & $+0.158$ & ${-}0.323$ & ${+}0.071$ & ${+}0.856$ & ${-}0.052$ & $+0.142/{+}0.071$ & $[-0.148,+0.535]$ & $0.6250$ & --- \\
 & \texttt{FixedPool 3e-4}\,$-$\,Gen.~0 (G2) & $-0.273$ & ${-}0.949$ & ${-}0.529$ & ${-}1.323$ & ${-}0.473$ & $-0.709/{-}0.529$ & $[-1.038,-0.404]$ & $0.0625$ & $615/3{,}298$ ($18.65\%$) \\
 & \texttt{FixedPool 3e-5}\,$-$\,\texttt{3e-4} (G2) & $+0.429$ & ${+}0.143$ & ${+}0.596$ & ${+}1.375$ & ${-}0.091$ & $\mathbf{+0.490}/{+}0.429$ & $[+0.106,+0.940]$ & $0.1250$ & $\mathbf{8/3{,}298}$ ($0.24\%$) \\
 & \texttt{FixedPool 1e-5}\,$-$\,\texttt{3e-4} (G2, descr.) & $+0.288$ & ${+}0.531$ & ${+}0.589$ & ${+}1.380$ & ${-}0.095$ & $+0.539/{+}0.531$ & $[+0.135,+0.992]$ & $0.1250$ & $7/3{,}298$ ($0.21\%$) \\
\midrule
\multirow{5}{*}{\texttt{Mix}}
 & \texttt{MultiStep}\,$-$\,\texttt{Warm-CW} (G3) & $+1.408$ & ${-}0.042$ & ${+}1.344$ & ${-}0.078$ & ${-}1.380$ & $+0.250/{-}0.042$ & $[-0.592,+1.098]$ & $0.9375$ & --- \\
 & \texttt{Online}\,$-$\,\texttt{FixedPool} (G2) & $+0.071$ & ${+}1.406$ & ${-}0.146$ & ${-}0.003$ & ${+}0.784$ & $+0.422/{+}0.071$ & $[-0.045,+0.971]$ & $0.3750$ & --- \\
 & \texttt{FixedPool 3e-4}\,$-$\,Gen.~0 (G2) & $-0.508$ & ${-}1.442$ & ${-}0.128$ & ${-}0.157$ & ${-}0.795$ & $-0.606/{-}0.508$ & $[-1.054,-0.216]$ & $0.0625$ & $402/2{,}410$ ($16.68\%$) \\
 & \texttt{FixedPool 3e-5}\,$-$\,\texttt{3e-4} (G2) & $+0.108$ & ${+}1.420$ & ${-}0.008$ & ${-}0.0003$ & ${+}0.799$ & $\mathbf{+0.464}/{+}0.108$ & $[+0.018,+1.010]$ & $0.2500$ & $\mathbf{6/2{,}410}$ ($0.25\%$) \\
 & \texttt{FixedPool 1e-5}\,$-$\,\texttt{3e-4} (G2, descr.) & $-0.002$ & ${+}1.451$ & ${-}0.150$ & ${-}0.002$ & ${+}0.780$ & $+0.416/{-}0.002$ & $[-0.061,+0.997]$ & $0.5000$ & $8/2{,}410$ ($0.33\%$) \\
\bottomrule
\end{tabular*}

\vspace{3pt}
\textbf{(b) Mutually exclusive holdout outcomes ($10$ holdout episodes per stair and arm, summits reach the time cap)}\\[2pt]
\setlength{\tabcolsep}{3.6pt}
\begin{tabular*}{\linewidth}{@{\extracolsep{\fill}}lcccc@{\hspace{12pt}}lcccc@{}}
\toprule
\textbf{\texttt{Blind-Rev} Arm} & \textbf{Summit} & \textbf{Cap (no S.)} & \textbf{QP} & \textbf{Physical} & \textbf{\texttt{Blind-Mix} Arm} & \textbf{Summit} & \textbf{Cap (no S.)} & \textbf{QP} & \textbf{Physical} \\
\midrule
Gen.~0 (Source) & $3$ & $0$ & $1$ & $6$ & Gen.~0 (Source) & $3$ & $0$ & $1$ & $6$ \\
\texttt{FixedPool 3e-4} & $0$ & $0$ & $2$ & $8$ & \texttt{FixedPool 3e-4} & $1$ & $0$ & $2$ & $7$ \\
\texttt{FixedPool 3e-5} & $1$ & $0$ & $4$ & $5$ & \texttt{FixedPool 3e-5} & $3$ & $0$ & $1$ & $6$ \\
\texttt{FixedPool 1e-5} & $1$ & $0$ & $5$ & $4$ & \texttt{FixedPool 1e-5} & $3$ & $0$ & $1$ & $6$ \\
\bottomrule
\end{tabular*}
\par\vspace{2pt}
\parbox{0.96\textwidth}{\scriptsize All $10$ high-LR controls ($3 \times 10^{-4}$) match archived fixed-pool Gen.~2 across $4{,}900/4{,}900$ tensors ($\max|\Delta| = 0.0$). Pooled witnessed OOD drops $72.6\times$: $1{,}017/5{,}708$ ($17.82\%$) to $14/5{,}708$ ($0.25\%$) at $3 \times 10^{-5}$ and $15/5{,}708$ ($0.26\%$) at $10^{-5}$. Residuals vs.\ Gen.~0: $-0.219/{-}0.171$ (\texttt{Rev}), $-0.142/{-}0.190$ (\texttt{Mix}); $3 \times 10^{-5} - 10^{-5}$ flips sign ($-0.048, p = 0.875$ vs.\ $+0.048, p = 0.3125$).}
\end{appxtable}

}]
\null
}{}

\end{document}